\documentclass{article}

\usepackage[main, final]{neurips_2026}

\usepackage[utf8]{inputenc} 
\usepackage[T1]{fontenc}    
\usepackage{url}            
\usepackage{booktabs}       
\usepackage{amsfonts}       
\usepackage{nicefrac}       
\usepackage{microtype}      
\usepackage{xcolor}         
\usepackage{graphicx}       
\usepackage{tikz}           
\usepackage{amsmath}        
\usepackage{amssymb}        
\usepackage{amsthm}         
\usetikzlibrary{arrows.meta, positioning, calc}
\usepackage{hyperref}       

\newtheorem{definition}{Definition}
\newtheorem{theorem}{Theorem}
\newtheorem{property}{Property}
\newtheorem{proposition}{Proposition}
\newtheorem{lemma}{Lemma}

\newcommand{\E}{\mathbb{E}}
\newcommand{\doop}{\mathrm{do}}
\newcommand{\ATE}{\mathrm{ATE}}
\newcommand{\CDE}{\mathrm{CDE}}
\newcommand{\NDE}{\mathrm{NDE}}
\newcommand{\NIE}{\mathrm{NIE}}
\newcommand{\PSE}{\mathrm{PSE}}
\newcommand{\indep}{\perp\!\!\!\perp}

\title{PE-SHAP: Causally Interpretable Path-Wise Shapley Explanations}

\author{%
  Maksym Buleshnyi\\
  Ukrainian Catholic University\\
  \texttt{maksym.buleshnyi.pn@ucu.edu.ua}\\
  \And
  Joshua R.~Loftus\\
  London School of Economics and Political Science\\
  \texttt{j.r.loftus@lse.ac.uk}\\
  \And
  Sakina Hansen\\
  London School of Economics and Political Science\\
  \texttt{s.a.hansen1@lse.ac.uk}\\
}

\begin{document}

\maketitle

\begin{abstract}
Shapley value-based explanations are widely used to attribute model predictions, but standard variants capture associative rather than causal relationships. Recent causally informed Shapley methods add a path-wise decomposition, but PW-SHAP's per-path values are built from conditional contrasts and need not add up to a total.
We propose PE-SHAP, a Shapley-inspired path-wise decomposition built on the portion-eliminated effect. Per-mediator values sum to the portion of the effect eliminated by fixing all mediators at every sample; this total aggregates to the Natural Indirect Effect at the population level when the pre-treatment inputs are independent of the mediators under the reference intervention, and the value of a block of mediators matches the Path-Specific Effect of its path under additive separability and path exclusivity. We validate PE-SHAP analytically and through Monte-Carlo experiments on synthetic SCMs with known path effects, and demonstrate it on real-world fairness case studies using the German Credit and COMPAS datasets.
\end{abstract}

\section{Introduction}
\label{sec:introduction}
Shapley value-based attribution methods \citep{shapley1951notes} are widely used to distribute the contribution of each feature to a model's prediction in a model-agnostic way. When features are causally linked, attribution methods that ignore these dependencies can produce misleading explanations.

Standard Shapley approaches either ignore the dependence among features or account for it only through correlations, and capture associations rather than causal effects \citep{rozenfeld2024causal}. Many existing approaches report only the total effect \citep{rozenfeld2024causal, frye2020asymmetric}, and some provide a decomposition into direct and indirect effects \citep{heskes2020causal, jung2022measuring, taufiq2023manifold}. Even with this decomposition, the indirect effect is reported as a single value, which can hide bias.

A better alternative is path-wise attribution, which splits the indirect effect across causal pathways. Two desirable properties of such a decomposition are that per-path values sum to an interpretable total, and that the value of fixing a set of mediators is the effect of an intervention. PW-SHAP~\citep{ter2023pwshap} builds its effects from conditional contrasts, which, as its authors note, do not add up to a total. Proposition~\ref{prop:pw-pe} relates them to our game.

We introduce PE-SHAP, the Shapley value of the portion-eliminated game, which targets a named mediation estimand, the average treatment effect minus the controlled direct effect ($\mathrm{ATE} - \mathrm{CDE}$), and is linked to two classical mediation-analysis quantities: the natural indirect effect (NIE), when the pre-treatment inputs are independent of the mediators under the reference intervention, and the path-specific effect (PSE), when a block of mediators enters the model additively and carries a single path. The paper combines analytic derivations on linear structural causal models (SCMs) with Monte-Carlo experiments on synthetic SCMs and real-world case studies on the COMPAS~\citep{angwin2022machine} and German Credit~\citep{hofmann1994uci} datasets. PE-SHAP assumes a known causal directed acyclic graph (DAG), applies to binary treatments only, and has combinatorial cost in the number of mediators. Assumptions and limitations are collected in Section~\ref{sec:limitations}, acronyms and notation are listed in Appendix~\ref{app:glossary}, and the mediation estimands are defined, with examples, in Appendix~\ref{app:definitions}. Our contributions:
\begin{itemize}
    \item We introduce PE-SHAP, the Shapley value of the portion-eliminated game, in which a coalition of mediators is valued by the part of the treatment's effect on the prediction that is removed when those mediators are fixed by intervention.
    \item Its per-mediator attributions sum to the portion eliminated by fixing all mediators at every reference sample, also when mediators interact.
    \item Where conditioning on mediators equals intervening on them, PW-SHAP's effect of a mediator is its contribution when fixed last in our game, while PE-SHAP averages over all orders.
    \item When the pre-treatment inputs are independent of the mediators, the total aggregates to the Natural Indirect Effect at the population level; when a block of mediators enters the model additively and carries a single path, its value coincides with that path's Path-Specific Effect.
    \item Each coalition value is a standard identification query, solved by the g-formula in Markovian graphs.
\end{itemize}
We validate PE-SHAP against existing path-wise methods on synthetic benchmarks with known analytic path effects and on the German Credit and COMPAS case studies.

\subsection{Background}
We explain a model $\hat{f}$ on features $X = (X_1, \dots, X_d)$. For a coalition $S \subseteq [d]$ with complement $\overline{S} = [d] \setminus S$, lowercase $x_S$ denotes fixed values and uppercase $X_{\overline{S}}$ the remaining random features. A value function $v : 2^{[d]} \to \mathbb{R}$ assigns each coalition a real payoff. The Shapley value~\citep{shapley1951notes,lundberg2017unified} of feature $i$ is the average marginal contribution across all orderings,
\[
\phi_i \;=\; \sum_{S \subseteq [d]\setminus\{i\}} \frac{|S|!\,(d-|S|-1)!}{d!}\bigl[v(S \cup \{i\}) - v(S)\bigr],
\]
and is uniquely characterised by efficiency, symmetry, dummy-player, and additivity (stated in Appendix~\ref{app:peshap-shapley}). Different choices of $v$ capture different notions of feature contribution; we review the variants relevant to this paper next.

\subsection{Related Work}

The interpretability of Shapley values, especially their causal meaning, depends on how the value function $v$ is defined. \emph{Marginal Shapley}~\citep{lundberg2017unified} uses $v(S) = \mathbb{E}[f(x_S, X_{\overline{S}})]$, ignoring feature dependencies and capturing only direct effects. \emph{Conditional Shapley}~\citep{aas2021explaining} uses $v(S) = \mathbb{E}[f(x_S, X_{\overline{S}}) \mid X_S = x_S]$, accounting for statistical dependencies but relying on correlations rather than causal relationships~\citep{rozenfeld2024causal}.

Several extensions integrate causal information directly. \emph{Asymmetric Shapley}~\citep{frye2020asymmetric} relaxes the symmetry property to compute contributions only over permutations that respect a given DAG. \emph{Causal Shapley}~\citep{heskes2020causal} modifies the value function to the interventional distribution $v(S) = \mathbb{E}[f(x_S, X_{\overline{S}}) \mid \mathrm{do}(X_S = x_S)]$, explicitly incorporating the causal graph and decomposing attributions into direct and indirect effects. The asymmetric variant assigns the full indirect effect to the root cause rather than splitting it among mediators~\citep{frye2020asymmetric}. \emph{do-Shapley}~\citep{jung2022measuring} uses $v(S)=\E[Y\mid\doop(X_S=x_S)]$.

More recently, \emph{Path-Wise Shapley}~\citep{ter2023pwshap} provides feature attributions along specific causal paths by expressing coalition Conditional Shapley values via the propensity score and the conditional average treatment effect (CATE) given the coalition, called a pseudo-CATE, aggregating these to quantify per-path contributions.

\emph{Shapley Flow}~\citep{wang2021shapley} distributes attribution along edges of a causal feature graph via a credit-propagation game whose edge credits are values of an internal flow game.

PW-SHAP gives differences of coalition-conditional CATEs, which are differences of controlled direct effects in the parallel-mediator setting its authors analyse, and Shapley Flow gives flow-game edge credits. The method we introduce next takes the portion-eliminated effect $\mathrm{ATE} - \mathrm{CDE}$, itself a mediation-analysis quantity, as its value function.

\section{Portion-eliminated Shapley values}
\label{sec:proposed-solution}
\begin{center}\fbox{\begin{minipage}{0.96\linewidth}
\textbf{What PE-SHAP measures.} A feature of interest (the treatment) changes the
prediction partly through other inputs that it causes (the mediators). The
\emph{portion-eliminated effect} of a set of mediators answers a blocking question:
how much of the treatment's effect on the prediction would disappear if its influence
through these mediators were disabled by pinning them? PE-SHAP is the Shapley-fair
division of that answer among the mediators.
do-Shapley \citep{jung2022measuring} asks how
much each feature causally contributes to the prediction. PW-SHAP
\citep{ter2023pwshap} asks how the conditional treatment contrast changes when a
mediator joins the conditioning set. PE-SHAP asks how much of the contrast is erased by
pinning the mediator, which is an intervention, not conditioning.
A positive portion-eliminated effect: the signed contrast
(treated minus untreated) is larger with the mediators free than with them pinned. A
negative one: pinning would raise the contrast. A mediator's PE-SHAP value averages
this comparison over the orders in which the other mediators are pinned.
PE-SHAP does not say which inputs the model reads: a mediator
that the model ignores can receive credit if fixing it changes inputs that the model
uses. Which method to use depends on the question; it is not a ranking.
\end{minipage}}\end{center}

\paragraph{Setup.} We explain a model $\hat f$ with inputs $X=(T,C)$, where
$T\in\{t',t\}$ is a binary feature of interest (the \emph{treatment}) and $C$ are the
remaining inputs. The prediction $\hat Y=\hat f(T,C)$ is a deterministic function of
the inputs. Note that throughout we use $\hat{Y}$ instead of the ground-truth outcome $Y$, as our goal is to explain the model's output rather than the true causal effect.
We assume a causal DAG $G$ over the inputs. Inputs that are descendants of
$T$ in $G$ are \emph{mediators}; the other inputs, $W$, are \emph{pre-treatment
covariates}. The mediators are divided into $K$ blocks $C_1,\dots,C_K$ (single
mediators unless stated otherwise). For $S\subseteq[K]$, $C_S$ collects the blocks in
$S$ and $c_S$ is a value for them.

\subsection{The portion-eliminated effect}
\begin{definition}[Portion-eliminated effect]\label{def:pe}
For $S\subseteq[K]$ and a value $c_S$, the controlled direct effect (CDE) of $T$ on
$\hat Y$ and the portion-eliminated (PE) effect of $C_S$ are
\begin{align}
\CDE_{\hat Y}(c_S) &= \E[\hat Y\mid \doop(T=t,\,C_S=c_S)]-\E[\hat Y\mid \doop(T=t',\,C_S=c_S)],\label{eq:cde}\\
\lambda_S(c_S) &= \ATE_{\hat Y}-\CDE_{\hat Y}(c_S),\label{eq:pe}
\end{align}
where $\ATE_{\hat Y}=\CDE_{\hat Y}(c_\emptyset)$ is the average treatment effect (ATE)
of $T$ on $\hat Y$.
\end{definition}

Both terms are contrasts of interventional expectations (rung two of the causal
hierarchy): no counterfactual assumption is needed to define $\lambda_S$. When $C_S$
is the set of mediators on a directed path $\pi$ we write $\lambda_\pi$.

$\lambda_S(c_S)$ is the part of the effect of $T$ that is removed when the mediators in
$S$ are fixed at $c_S$, so that they can neither respond to $T$ nor interact with it at
any other value. In the four-way decomposition of \citet{vanderweele2014unification},
it equals the pure indirect effect plus the mediated and reference interactions, a named
estimand of mediation analysis \citep{robins1992identifiability,vanderweele2013policy}. The reference interaction
depends on $c_S$ and can be non-zero even where $T$ barely moves the mediator. Under
the condition of Theorem~\ref{thm:population-effect-nie} it averages to zero over the
$t'$-world for the set of all mediators.

\subsection{The game and its Shapley values}\label{sec:game}
The portions eliminated by single blocks, $\lambda_j$, need not sum to the portion
eliminated by all mediators when blocks share a path or interact. To obtain an
efficient allocation, we treat the mediator blocks as players in a cooperative game.
Since $\lambda_S(c_S)$ is defined for arbitrary sets of blocks, it serves as a value
function:
\begin{equation}
\label{eq:pe-game}
  v^{\mathrm{PE}}(S, x) = \lambda_S(c_S),
  \qquad v^{\mathrm{PE}}(\emptyset, x) = 0.
\end{equation}
Applying the standard Shapley formula, the portion-eliminated Shapley value of block
$C_j$ at sample $x$ is
\begin{equation}
\label{eq:peshap-shapley}
  \phi_j^{\mathrm{PE}}(x)
  = \sum_{S \subseteq [K] \setminus \{j\}}
  \frac{|S|!\,(K - |S| - 1)!}{K!}
  \Big[ v^{\mathrm{PE}}(S \cup \{j\},\, x) - v^{\mathrm{PE}}(S,\, x) \Big].
\end{equation}
Because $v^{\mathrm{PE}}$ is a cooperative game with $v^{\mathrm{PE}}(\emptyset)=0$,
efficiency, symmetry, dummy player and additivity hold at the level of the estimand,
whatever the identification strategy (Appendix~\ref{app:proofs}). In particular,
efficiency gives $\sum_{j=1}^{K} \phi_j^{\mathrm{PE}}(x) = \lambda_{\mathrm{all}}(c_{\mathrm{all}})$,
so the treatment effect decomposes as
\begin{equation}
\label{eq:local-decomp}
  \mathrm{ATE}_{\hat{Y}} =
  \underbrace{\mathrm{CDE}_{\hat{Y}}(\mathbf{C}_{\mathrm{all}} = \mathbf{c_\mathrm{all}})}_{\text{direct}}
  + \underbrace{\sum_{j=1}^K \phi_j^{\mathrm{PE}}(x)}_{\text{eliminated}}.
\end{equation}
The identity decomposes the population-average effect with the mediators pinned at
the values of sample $x$; it is not a decomposition of an individual treatment effect.
Pre-treatment covariates are averaged over. The portion-eliminated effect
$\lambda_{C_S}(c_S)$ evaluates the game at a single coalition, while the Shapley value
$\phi_j^{\mathrm{PE}}(x)$ averages a player's marginal contribution over coalitions.
When each path has a unique mediator and mediators do not interact, the two coincide
($\phi_j^{\mathrm{PE}}(x) = \lambda_{C_j}(c_j)$). When mediators interact or are shared
across paths, the single-coalition values $\lambda_{C_j}(c_j)$ need not sum to the
portion eliminated by fixing all mediators, while the Shapley values always do.

\paragraph{Choosing the players.}
Single mediators are the default players. Blocks are useful when the question is posed
at the level of a path. With parallel paths $T\to C_j\to\hat Y$ a block is a path. On a
serial chain, single mediators divide the portion eliminated by the one path among its
blocking points. When several paths share a mediator there is no partition into
disjoint paths; we then use the node-level game, which keeps efficiency
(Appendix~\ref{app:examples} has an example). A per-path reading then needs a chosen
disjoint blocking or a separate game on overlapping groups, and we do not claim a
unique path-level decomposition. Like any Shapley allocation, $\phi^{\mathrm{PE}}$ is
not invariant to merging or splitting players: the player set is a modelling choice
and must be reported.

\subsection{Links to mediation estimands}
The next theorem gives sufficient conditions for the raw block value $\lambda_\pi$ to equal the classical path-specific effect of~\citet{avin2005identifiability} along a single path.

\begin{theorem}[Path-specific interpretation of $\lambda_\pi$ under additive separability]\label{thm:lambda-pse}
Let $\pi$ be a directed path from $T$ to $\hat Y$ with at least one internal node, and let $C_\pi$ consist exactly of its mediators. Suppose $C_\pi$ contributes to $\hat{Y}$ as a separate additive term with no interaction with $T$ or any other input to $\hat{Y}$, no element of $C_\pi$ is an ancestor of any element of $\mathbf{W} = \mathrm{Pa}(\hat{Y}) \setminus (\{T\} \cup C_\pi)$ (the other inputs that $\hat f$ reads), and $\pi$ is the only directed path from $T$ to $\hat Y$ through a node of $C_\pi$ (\emph{path exclusivity}). Then, for every $c_\pi$,
\[
\lambda_\pi(c_\pi) = \PSE_\pi,
\]
where $\PSE_\pi$ denotes the path-specific effect of $T$ on $\hat{Y}$ along $\pi$ (Definition~\ref{def:pse}). The proof is in Appendix~\ref{app:proof-lambda-pse}.
\end{theorem}

Additive separability is a strong assumption that rules out essentially all realistic black-box models. With interactions, $\lambda_\pi$ is instead the portion eliminated described above, a different quantity from the PSE, and a per-mediator Shapley value is in general not a path-specific effect.

Natural effects compare a treated prediction with the mediators at their untreated
values, so they mix two worlds. In general, they can be computed from interventions only
under a \emph{cross-world independence} assumption \citep[Theorem~1]{pearl2001direct}.
For a fixed model this assumption holds automatically: its prediction is a fixed
function of its inputs, and every descendant of $T$ that it reads is among them
(Appendix~\ref{thm:population-effect-nie-proof}). One further condition then links the
portion eliminated to the natural indirect effect. Write $W$ for the pre-treatment
inputs and $\mathbf C_{\mathrm{all}}$ for all mediators.

\begin{lemma}[Natural direct effect of a fixed model]\label{lem:nde}
If $W$ and $\mathbf C_{\mathrm{all}}$ are independent under $\doop(T=t')$, the natural
direct effect is the controlled direct effect averaged over the mediator values under
$t'$:
\[
\NDE_{\hat Y}=\int\CDE_{\hat Y}(c)\,dP(c\mid\doop(T=t')).
\]
\end{lemma}

\begin{theorem}[Aggregation to the natural indirect effect]\label{thm:population-effect-nie}
The cross-world independence holds for $\hat Y$ by construction. If, in addition, $W$
and $\mathbf C_{\mathrm{all}}$ are independent under $\doop(T=t')$, then
\[
\NIE_{\hat Y}=\int \lambda_{\mathbf C_{\mathrm{all}}}(c)\,dP(c\mid\doop(T=t')).
\]
\end{theorem}

The independence of $W$ and the mediators lets the average run over the mediators
alone. It holds, for instance, if there are no pre-treatment inputs, or if $G$ has no
hidden common causes and every ancestor of a mediator is $T$ or a mediator. It fails
when a pre-treatment input affects a mediator, as in our COMPAS study,
where we report the portion eliminated and make no claim about the natural indirect
effect. Population summaries below average $\phi^{\mathrm{PE}}_j(x)$ over the mediator
values of the $t'$ arm, which follow $P(c\mid\doop(t'))$ when $T$ is unconfounded with
the mediators, as in our synthetic benchmarks.

\subsection{Identification beyond the conditioning shortcut, and estimation}\label{sec:identification}
Definition~\ref{def:pe} is stated with interventions, while data give conditional
expectations. We first state when conditioning on $T$ and $C_S$ gives the same contrast
as intervening on them, so that a coalition value can be read off observed data. The
conditional contrast is also the building block of PW-SHAP (\S\ref{sec:comparison}).

\begin{definition}[Coalition-conditional contrast]\label{def:ccate}
$\Delta_t(c_S)=\E[\hat Y\mid T=t,C_S=c_S]-\E[\hat Y\mid T=t',C_S=c_S]$.
This is the coalition-wise Shapley effect of \citet[Definition~3.1]{ter2023pwshap};
we call it the coalition conditional ATE (C-CATE).
\end{definition}

\begin{property}[Conditioning shortcut]\label{prop:cde-of-coalition-pishap}
Assume (i) $G$ is Markovian and every back-door path from $T$ to $\hat Y$ is blocked by
the empty set, and (ii) every ancestor of $C_S$ lies in $\{T\}\cup C_S$. Then, for every
$c_S$ with positive density in both arms,
$\CDE_{\hat Y}(c_S)=\Delta_t(c_S)$, and $\lambda_S(c_S)=\ATE_{\hat Y}-\Delta_t(c_S)$.
\end{property}

The conditions hold for every coalition when $G$ is Markovian, $T$ has no parents and
the mediators are parallel with no cause other than $T$ (benchmark S2 of
\S\ref{sec:experiments}). They fail for a downstream mediator on a chain, and for every
non-empty coalition when a pre-treatment input causes one of its mediators or is
associated with $T$ (S3, COMPAS). There we use the g-formula. The conditions are
only sufficient. The equality can hold where they fail, and their failure says nothing
about identification.

\paragraph{Identification.}
We identify $\lambda_S(c_S)$ from observational data under a known DAG, Markovianity, and positivity. When Property~\ref{prop:cde-of-coalition-pishap} holds, $\lambda_S(c_S)$ admits a direct expression in terms of the Coalition Conditional ATE, $\lambda_S(c_S) = \mathrm{ATE}_{\hat Y} - \Delta_t(c_S)$. When the property fails, $\mathrm{CDE}_{\hat{Y}}(C_S = c_S)$ is computed via the g-formula (back-door criterion, App.~\ref{thm:backdoor}) applied to the joint intervention $\mathrm{do}(T, C_S)$, adjusting for the unblocked ancestors of $C_S$. More generally, because $\hat Y$ is a known function of its inputs,
\begin{equation}\label{eq:do-inputs}
\E[\hat Y\mid\doop(T=\tau,C_S=c_S)]=\int \hat f(\tau,c_S,c_{\bar S},w)\,dP(c_{\bar S},w\mid\doop(T=\tau,C_S=c_S)),
\end{equation}
so $\lambda_S(c_S)$, which by Definition~\ref{def:pe} combines four such terms ($\tau=t,t'$, with and without $C_S$ fixed), is identified whenever the interventional law of the model's inputs is. With latent confounding among the inputs, identification results such as the ID algorithm \citep{shpitser2006identification} are applied to the input laws that a query needs, and any consistent estimator of an identified functional can be used, including neural causal models \citep{xia2021causal,parafita2022estimand}. When a query is not identified, bounds on the coalition values of a bounded prediction give bounds on $\phi^{\mathrm{PE}}$ by linearity of the Shapley value. These bounds are valid but in general not sharp. The population-level Theorem~\ref{thm:population-effect-nie} additionally assumes that $W$ and the mediators are independent under $\doop(T=t')$.

All methods compared in \S\ref{sec:comparison} need causal knowledge from the analyst, of different kinds (Appendix~\ref{app:methods-full}). PE-SHAP's is a graph under which the coalition queries are identified, the same kind as do-Shapley's \citep{jung2022measuring}.

\paragraph{Estimation.}
Each expectation in \eqref{eq:do-inputs} is an average of the model's predictions, so we
estimate it by Monte Carlo over draws of the free inputs. Where
Property~\ref{prop:cde-of-coalition-pishap} holds the draws come from
$P(c_{\bar S}\mid T=\tau,C_S=c_S)$, and otherwise from the law in \eqref{eq:do-inputs} by
the g-formula. Our synthetic benchmarks use the g-formula (\S\ref{sec:experiments}), and
the scaling study and the real-data studies use each group's observed rows
(Appendices~\ref{app:scaling} and~\ref{sec:real-data-setup}).

\subsection{Comparison with existing methods}\label{sec:comparison}
Table~\ref{tab:methods} (Appendix~\ref{app:methods-full}) states what each causal Shapley method computes and which
question it answers.

PE-SHAP is the appropriate choice for a blocking question about one feature. It asks how
much of the feature's effect on the prediction would be removed by fixing each mediator by
intervention, with shares that sum to the total removed. It needs the directions of the
edges among the mediators, and it queries the model at input combinations that can be
rare in the data. For the contribution of every feature to one prediction, Causal
Shapley or do-Shapley apply. For credit that respects a causal ordering, Asymmetric
Shapley applies. For how the conditional contrast changes when a covariate joins the
conditioning set, PW-SHAP applies. For edge-level credit of the difference between two
predictions, Shapley Flow applies. The choice among them depends on the question, not on
a ranking.

\paragraph{PW-SHAP.} PW-SHAP's main effect, through a covariate $C_j$, is
$\Psi_j(c)=\Delta_t(c)-\Delta_t(c_{-j})$ \citep[Definition~3.2]{ter2023pwshap}, with
$\Delta_t$ the C-CATE of Definition~\ref{def:ccate}: the change in the contrast when
$C_j$ is added last to the conditioning set. As its authors note, these effects do not
add up to a total (their \S3.3).

\begin{proposition}[PW-SHAP's effect as a position in the PE game]\label{prop:pw-pe}
Let $G$ be Markovian with no pre-treatment inputs, and let $C_j$ be a mediator that is
not a parent of another mediator. Then, at every sample $x$ whose mediator values $c$
have positive density in both arms,
\[
-\Psi_j(c)=v^{\mathrm{PE}}(\mathrm{all},x)-v^{\mathrm{PE}}(\mathrm{all}\setminus\{j\},x),
\]
the contribution of $C_j$ when it is fixed last; $\phi^{\mathrm{PE}}_j(x)$ averages its
contribution over all orders of fixing.
\end{proposition}

This follows from Property~\ref{prop:cde-of-coalition-pishap}. Both sets used by
$\Psi_j$, all mediators and all but $C_j$, are \emph{closed} (no member has a parent
among the mediators outside the set), so conditioning on them equals fixing them.
PW-SHAP's authors read each conditional contrast as a controlled direct effect when each
mediator depends only on the treatment, and so $\Psi_j$ as a difference of two (their \S6.3). Their supplement adds a \emph{path-level} effect,
which takes out a whole path. When no mediator outside the path has a parent on it, it is, with the sign reversed, the
path fixed last (Appendix~\ref{app:pw}). For the additive true response on S1,
each $\Psi_j$ is zero but the path-level effect returns the chain's full effect. PW-SHAP
keeps the effect but does not split it.

None of this makes PW-SHAP wrong. It answers a conditional question and, unlike PE-SHAP, does
not need the directions of the edges between mediators. Appendix~\ref{app:pw} also says
when $\Psi_j$ is zero.

\section{Experiments and results}
\label{sec:experiments-results}

\subsection{Validating PE-SHAP on synthetic data}
\label{sec:experiments}

We validate PE-SHAP empirically against PW-SHAP~\citep{ter2023pwshap} and Causal Shapley~\citep{heskes2020causal} on three synthetic benchmarks, each generated from a structural causal model (SCM) with known analytic path effects. In every experiment we explain a trained multilayer perceptron (MLP) regressor. The SCM is used only to provide ground-truth reference values and to sample training data.

\subsubsection{Benchmarks}

The three benchmarks (Figure~\ref{fig:sem-dgps}) are the two worked examples of Appendix~\ref{app:examples} taken in isolation, together with a third data-generating process (DGP) that combines them under confounding and nonlinearity. S1 and S2 correspond directly to the SCMs derived in Appendix~\ref{app:examples}, so their analytic path effects are already known to the reader. S3 contains a confounder $W$, a chain path via the $M_1 M_2$ term, a parallel path with interaction via $T M_1$, and nonlinearity via $M_1^2$.

\begin{figure}[htbp]
\centering
\tikzset{
  sem/.style={every node/.style={draw, circle, minimum size=0.6cm,
              inner sep=0.5pt, align=center, font=\scriptsize}, ->, >=Stealth}
}

\begin{minipage}[t]{0.32\textwidth}
  \centering
  \textbf{\small S1 --- Chain}\\[4pt]
  \begin{tikzpicture}[sem, scale=0.7, transform shape]
    \node (T)  at (0,-0.8)    {$T$};
    \node (M1) at (1.5,-0.8)  {$M_1$};
    \node (M2) at (3.0,-0.8)  {$M_2$};
    \node (Y)  at (4.5,-0.8)  {$Y$};
    \node (Yh) at (4.5,0.8)   {$\hat Y$};
    \draw[->] (T)  to (M1);
    \draw[->] (M1) to (M2);
    \draw[->] (M2) to (Y);
    \draw[->, bend left=40] (T) to (Y);
    \draw[->, dashed, bend left=15] (T)  to (Yh);
    \draw[->, dashed, bend left=15] (M1) to (Yh);
    \draw[->, dashed, bend left=15] (M2) to (Yh);
  \end{tikzpicture}
\end{minipage}%
\hfill
\begin{minipage}[t]{0.32\textwidth}
  \centering
  \textbf{\small S2 --- Parallel}\\[4pt]
  \begin{tikzpicture}[sem, scale=0.7, transform shape]
    \node (T)  at (0,0)      {$T$};
    \node (M1) at (2,0.75)   {$M_1$};
    \node (M2) at (2,-0.75)  {$M_2$};
    \node (Y)  at (4,0)      {$Y$};
    \node (Yh) at (4,1.4)    {$\hat Y$};
    \draw[->, bend left=10]  (T) to (M1);
    \draw[->, bend right=10] (T) to (M2);
    \draw[->, bend left=10]  (M1) to (Y);
    \draw[->, bend right=10] (M2) to (Y);
    \draw[->] (T) to (Y);
    \draw[->, dashed, bend left=20] (T)  to (Yh);
    \draw[->, dashed, bend left=15] (M1) to (Yh);
    \draw[->, dashed, bend left=15] (M2) to (Yh);
  \end{tikzpicture}
\end{minipage}%
\hfill
\begin{minipage}[t]{0.32\textwidth}
  \centering
  \textbf{\small S3 --- Combined}\\[4pt]
  \begin{tikzpicture}[sem, scale=0.7, transform shape]
    \node (W)  at (0,0.8)    {$W$};
    \node (T)  at (0,-0.8)   {$T$};
    \node (M1) at (2,0)      {$M_1$};
    \node (M2) at (2,-1.6)   {$M_2$};
    \node (Y)  at (4,-0.8)   {$Y$};
    \node (Yh) at (4,0.8)    {$\hat Y$};
    \draw[->] (W) to (T);
    \draw[->, bend left=25] (W) to (Y);
    \draw[->, bend left=15] (T) to (M1);
    \draw[->, bend right=15] (T) to (M2);
    \draw[->] (M1) to (M2);
    \draw[->, bend left=15] (M1) to (Y);
    \draw[->, bend right=15] (M2) to (Y);
    \draw[->] (T) to (Y);
    \draw[->, dashed, bend left=15] (W)  to (Yh);
    \draw[->, dashed, bend left=15] (T)  to (Yh);
    \draw[->, dashed, bend left=15] (M1) to (Yh);
    \draw[->, dashed, bend left=15] (M2) to (Yh);
  \end{tikzpicture}
\end{minipage}

\caption{Data-generating processes for the path-wise benchmarks (S1 - S3). Solid arrows: true SCM; dashed arrows: black-box model $\hat Y$ inputs. Structural equations in Appendix~\ref{app:results}.}
\label{fig:sem-dgps}
\end{figure}
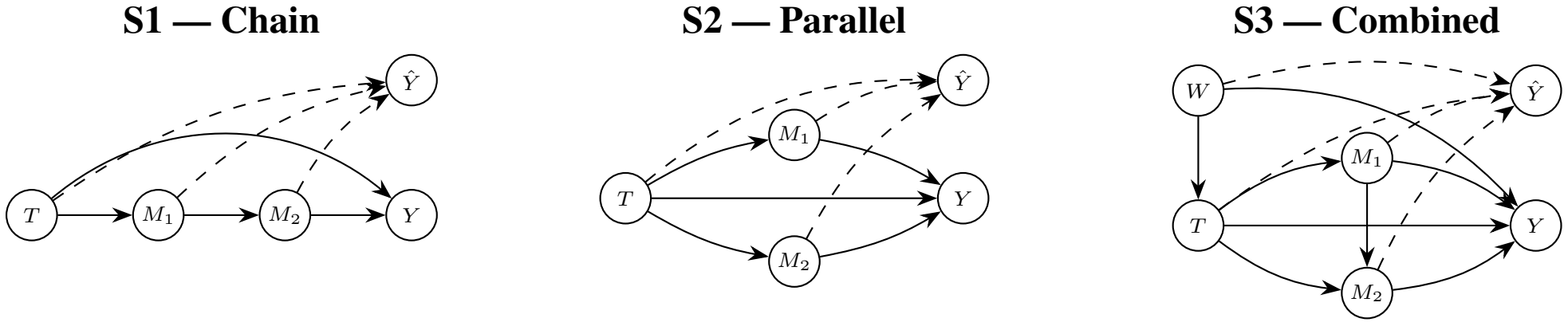

\subsubsection{Population-level attributions}
\label{sec:exp-results}
Table~\ref{tab:main-results} reports population-level path attributions for all three benchmarks side by side. Each cell is the mean $\pm$ standard deviation (SD) over $R = 20$ independent runs, each using fresh data and a retrained model, with the per-sample attributions averaged over the test distribution. Each run draws $N = 10{,}000$ samples from the SCM and uses a 95/5 split: $9{,}500$ train the MLP regressor (two hidden layers of $64$ units) and $500$ are held out for attribution. Per-sample attributions are computed on the untreated subset. PE-SHAP's coalition values are estimated with the g-formula along the true graph (\S\ref{sec:identification}). Each mediator's distribution given its parents is learned from the training rows by linear regression, with $2{,}000$ Monte Carlo draws per coalition and $200{,}000$ for the ATE. PW-SHAP's conditional contrasts are estimated within each arm. Columns $M_1$, $M_2$, and $M_{1,2}$ identify the mediator (or pair of mediators) under investigation.

\begin{table*}[t]
\centering
\footnotesize
\setlength{\tabcolsep}{2pt}
\caption{Path-wise attributions on S1--S3: mean $\pm$ SD over 20 runs, averaged over untreated held-out references; in brackets, the value for an ideal model (the true outcome function). The PE and PW cells of S3 use the references with $-0.2<W<0.8$, where both treatments occur. PW-SHAP is shown as $-\Psi_j$ (sign reversed; Proposition~\ref{prop:pw-pe}); its $M_{1,2}$ column takes both mediators as one block. Bottom row: the model's $\mathrm{NIE}_{\hat Y}$, computed with the true mediator mechanisms.}
\label{tab:main-results}
\resizebox{\textwidth}{!}{%
\begin{tabular}{l ccc | ccc | ccc}
\toprule
& \multicolumn{3}{c|}{\textbf{S1}} & \multicolumn{3}{c|}{\textbf{S2}} & \multicolumn{3}{c}{\textbf{S3}} \\
\cmidrule(lr){2-4} \cmidrule(lr){5-7} \cmidrule(lr){8-10}
\textbf{Met.} & $M_1$ & $M_2$ & $M_{1,2}$ & $M_1$ & $M_2$ & $M_{1,2}$ & $M_1$ & $M_2$ & $M_{1,2}$ \\
\midrule
PE & $.28{\scriptstyle\pm.02}\,{\scriptstyle(.28)}$ & $.28{\scriptstyle\pm.01}\,{\scriptstyle(.28)}$ & $.56{\scriptstyle\pm.03}\,{\scriptstyle(.56)}$ & $.34{\scriptstyle\pm.03}\,{\scriptstyle(.34)}$ & $-.63{\scriptstyle\pm.02}\,{\scriptstyle(-.63)}$ & $-.29{\scriptstyle\pm.03}\,{\scriptstyle(-.29)}$ & $-.35{\scriptstyle\pm.03}\,{\scriptstyle(-.385)}$ & $.04{\scriptstyle\pm.01}\,{\scriptstyle(.065)}$ & $-.30{\scriptstyle\pm.03}\,{\scriptstyle(-.32)}$ \\
PW & $.00{\scriptstyle\pm.02}\,{\scriptstyle(.00)}$ & $.00{\scriptstyle\pm.01}\,{\scriptstyle(.00)}$ & $.56{\scriptstyle\pm.03}\,{\scriptstyle(.56)}$ & $.20{\scriptstyle\pm.03}\,{\scriptstyle(.20)}$ & $-.76{\scriptstyle\pm.03}\,{\scriptstyle(-.77)}$ & $-.29{\scriptstyle\pm.03}\,{\scriptstyle(-.29)}$ & $-.12{\scriptstyle\pm.02}\,{\scriptstyle(-.128)}$ & $.00{\scriptstyle\pm.01}\,{\scriptstyle(.00)}$ & $-.30{\scriptstyle\pm.03}\,{\scriptstyle(-.32)}$ \\
\midrule
$\mathrm{NIE}_{\hat Y}$ & --- & --- & $.55{\scriptstyle\pm.02}\,{\scriptstyle(.56)}$ & --- & --- & $-.29{\scriptstyle\pm.03}\,{\scriptstyle(-.29)}$ & --- & --- & $-.30{\scriptstyle\pm.01}\,{\scriptstyle(-.32)}$ \\
\bottomrule
\end{tabular}}
\end{table*}

On S1, PW-SHAP's per-mediator attributions to $M_1$ and $M_2$ are essentially zero, although the chain carries the whole indirect effect of $0.56$. Conditioning on $M_2$ breaks $\hat Y$'s dependence on $M_1$, so the chain effect appears in PW-SHAP's path-level effect, which treats the two mediators as one block, but not in its per-mediator effects. PE-SHAP's joint coalition recovers the full NIE because fixing any mediator on a chain blocks the entire path; for the true outcome function, Shapley aggregation splits this equally between $M_1$ and $M_2$.

On S2, PW-SHAP's effects with the sign reversed are the two mediators' contributions when fixed last in the PE game (Proposition~\ref{prop:pw-pe}). For the true function they are $0.20$ and $-0.77$, which sum to $-0.57$, about twice the $-0.29$ removed by fixing both mediators. PE-SHAP's $\phi^{\mathrm{PE}}_{M_1}$ and $\phi^{\mathrm{PE}}_{M_2}$ sum to the joint portion eliminated at each reference; its average over the untreated references equals the model's NIE here.

On S3, PW-SHAP averages to zero for $M_2$ because freezing $M_1$ at its observed value makes the per-sample $\Psi_{M_2}$ proportional to $m_1$, which has approximately zero mean (since $\mathbb{E}[M_1\mid T{=}0]=0$ in this DGP). Every PE-SHAP coalition value on S3 is computed via the g-formula, since $W$ is associated with $T$; for $M_2$ alone, Property~\ref{prop:cde-of-coalition-pishap} also fails because $M_1$ is an ancestor of $M_2$. PE-SHAP's values differ from the ideal model's by up to $0.04$. By construction, its mediator allocations sum to the joint portion eliminated.

Table~\ref{tab:causal-shapley} (Appendix~\ref{app:results}) reports the direct and aggregate indirect parts of $T$'s Causal Shapley attribution.

\subsubsection{Local-level decomposition}
\label{sec:exp-decomposition}
Population-level attributions average over the test distribution and can mask how the per-path effects vary from one prediction to the next. To examine that variation, we now investigate local decompositions on individual samples.

\begin{figure}[t]
\centering
\begin{tikzpicture}[
  every node/.style={font=\small},
]

\def\scl{3}
\def\axmin{-0.75}
\def\axmax{0.35}

\def\panAy{-1.0}

\node[anchor=south, font=\bfseries\small] at ({(\axmin+\axmax)/2*\scl}, \panAy+1.35)
  {$\mathbf{x}_1$\,$\scriptstyle{(M_1{=}0.50)}$};

\fill[blue!60]  (0, \panAy+0.9) rectangle ({0.247*\scl}, \panAy+1.2);
\fill[red!60]   (0, \panAy+0.45) rectangle ({-0.623*\scl}, \panAy+0.75);
\fill[purple!50] (0, \panAy+0.0) rectangle ({-0.376*\scl}, \panAy+0.3);

\draw[thick] ({(0.247-0.015)*\scl}, \panAy+1.05) -- ({(0.247+0.015)*\scl}, \panAy+1.05);
\draw[thick] ({(0.247-0.015)*\scl}, \panAy+1.01) -- ({(0.247-0.015)*\scl}, \panAy+1.09);
\draw[thick] ({(0.247+0.015)*\scl}, \panAy+1.01) -- ({(0.247+0.015)*\scl}, \panAy+1.09);

\draw[thick] ({(-0.623-0.033)*\scl}, \panAy+0.6) -- ({(-0.623+0.033)*\scl}, \panAy+0.6);
\draw[thick] ({(-0.623-0.033)*\scl}, \panAy+0.56) -- ({(-0.623-0.033)*\scl}, \panAy+0.64);
\draw[thick] ({(-0.623+0.033)*\scl}, \panAy+0.56) -- ({(-0.623+0.033)*\scl}, \panAy+0.64);

\node[anchor=east, font=\footnotesize] at ({-0.92*\scl}, \panAy+1.05)
  {$\phi^{\mathrm{PE}}_{M_1}$};
\node[anchor=east, font=\footnotesize] at ({-0.92*\scl}, \panAy+0.6)
  {$\phi^{\mathrm{PE}}_{M_2}$};
\node[anchor=east, font=\footnotesize] at ({-0.92*\scl}, \panAy+0.15)
  {$\textstyle\sum\phi^{\mathrm{PE}}$};

\node[anchor=west, font=\scriptsize] at ({(0.247+0.015)*\scl+0.08}, \panAy+1.05) {$+0.25$};
\node[anchor=east, font=\scriptsize] at ({(-0.623-0.033)*\scl-0.08}, \panAy+0.6) {$-0.62$};
\node[anchor=east, font=\scriptsize] at ({-0.376*\scl-0.08}, \panAy+0.15) {$-0.38$};

\draw[->] ({\axmin*\scl}, \panAy-0.15) -- ({\axmax*\scl+0.1}, \panAy-0.15);
\foreach \v in {-0.6,-0.4,-0.2,0,0.2} {
  \draw ({\v*\scl}, \panAy-0.21) -- ({\v*\scl}, \panAy-0.09);
  \node[below, font=\scriptsize] at ({\v*\scl}, \panAy-0.21) {\v};
}

\def\panBy{-1.0}

\begin{scope}[xshift=5.4cm]
\node[anchor=south, font=\bfseries\small] at ({(\axmin+\axmax)/2*\scl}, \panBy+1.35)
  {$\mathbf{x}_2$\,$\scriptstyle{(M_1{=}1.50)}$};

\fill[red!60]    (0, \panBy+0.9) rectangle ({-0.169*\scl}, \panBy+1.2);
\fill[red!60]    (0, \panBy+0.45) rectangle ({-0.346*\scl}, \panBy+0.75);
\fill[purple!50] (0, \panBy+0.0) rectangle ({-0.515*\scl}, \panBy+0.3);

\draw[thick] ({(-0.169-0.072)*\scl}, \panBy+1.05) -- ({(-0.169+0.072)*\scl}, \panBy+1.05);
\draw[thick] ({(-0.169-0.072)*\scl}, \panBy+1.01) -- ({(-0.169-0.072)*\scl}, \panBy+1.09);
\draw[thick] ({(-0.169+0.072)*\scl}, \panBy+1.01) -- ({(-0.169+0.072)*\scl}, \panBy+1.09);

\draw[thick] ({(-0.346-0.041)*\scl}, \panBy+0.6) -- ({(-0.346+0.041)*\scl}, \panBy+0.6);
\draw[thick] ({(-0.346-0.041)*\scl}, \panBy+0.56) -- ({(-0.346-0.041)*\scl}, \panBy+0.64);
\draw[thick] ({(-0.346+0.041)*\scl}, \panBy+0.56) -- ({(-0.346+0.041)*\scl}, \panBy+0.64);

\node[anchor=east, font=\footnotesize] at ({-0.92*\scl}, \panBy+1.05)
  {$\phi^{\mathrm{PE}}_{M_1}$};
\node[anchor=east, font=\footnotesize] at ({-0.92*\scl}, \panBy+0.6)
  {$\phi^{\mathrm{PE}}_{M_2}$};
\node[anchor=east, font=\footnotesize] at ({-0.92*\scl}, \panBy+0.15)
  {$\textstyle\sum\phi^{\mathrm{PE}}$};

\node[anchor=east, font=\scriptsize] at ({(-0.169-0.072)*\scl-0.08}, \panBy+1.05) {$-0.17$};
\node[anchor=east, font=\scriptsize] at ({(-0.346-0.041)*\scl-0.08}, \panBy+0.6) {$-0.35$};
\node[anchor=east, font=\scriptsize] at ({-0.515*\scl-0.08}, \panBy+0.15) {$-0.52$};

\draw[->] ({\axmin*\scl}, \panBy-0.15) -- ({\axmax*\scl+0.1}, \panBy-0.15);
\foreach \v in {-0.6,-0.4,-0.2,0,0.2} {
  \draw ({\v*\scl}, \panBy-0.21) -- ({\v*\scl}, \panBy-0.09);
  \node[below, font=\scriptsize] at ({\v*\scl}, \panBy-0.21) {\v};
}
\end{scope}

\end{tikzpicture}

\caption{Local attributions for two treated samples ($T = 1$, $M_2 = 0.70$) under S2: $\mathbf{x}_1$ with $M_1 = 0.50$ and $\mathbf{x}_2$ with $M_1 = 1.50$. Bars: mean over 20 runs, each with fresh data and a retrained MLP; error bars: SD across runs. Ideal-model values (true outcome function): $\phi^{\mathrm{PE}}=(0.24,-0.63)$ at $\mathbf{x}_1$ and $(-0.24,-0.35)$ at $\mathbf{x}_2$.}
\label{fig:local-decomposition}
\end{figure}
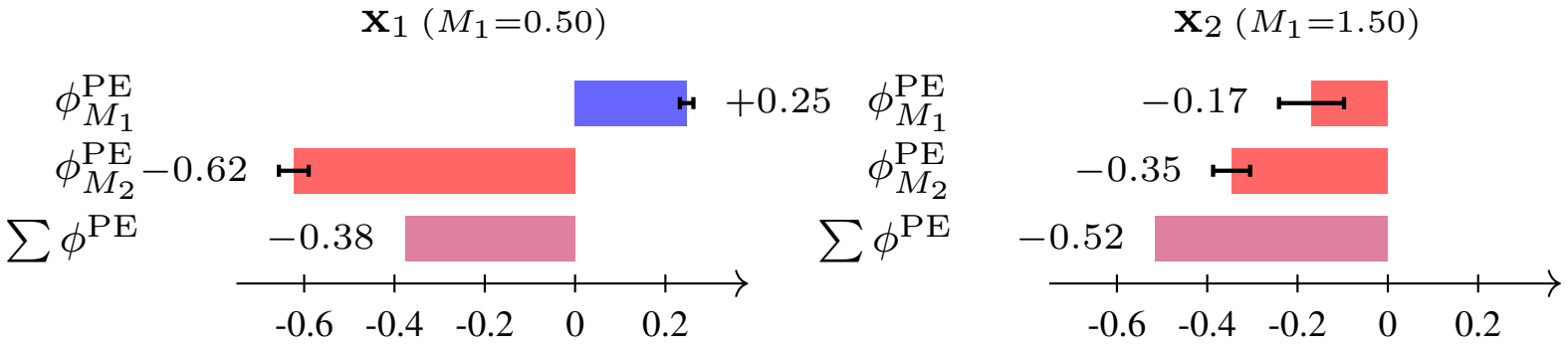

Figure~\ref{fig:local-decomposition} shows local PE-SHAP decompositions for two samples with $T = 1$ and $M_2 = 0.70$ from the parallel-mediator DGP (S2). Each run draws $N = 10{,}000$ samples from the SCM and uses a 98/2 split: $9{,}800$ train the MLP regressor (hidden layers $(64, 64)$) and $200$ are held out. PE-SHAP's coalition values use the g-formula sampler of Table~\ref{tab:main-results} with $20{,}000$ draws per coalition. Companion raw $\lambda$, PW-SHAP $\Psi$, and Causal Shapley values on the same samples are reported in App.~\ref{sec:local-decomposition-side-table} (Table~\ref{tab:local-decomposition-side}).

Note that by Shapley efficiency, the per-mediator values $\phi_{M_1}^{\mathrm{PE}}$ and $\phi_{M_2}^{\mathrm{PE}}$ sum to the portion eliminated by fixing both mediators, $\lambda_{M_1, M_2}$. Recall that $\lambda_{M_1}(m_1)=\mathrm{ATE}-\mathrm{CDE}(m_1)$ measures how pinning $M_1$ at $m_1$ would change the treated-minus-untreated contrast: positive means that pinning lowers it, negative that pinning raises it.

For sample $\mathbf{x}_1$ ($M_1 = 0.50$), $\lambda_{M_1}$ is slightly positive. Pinning at the natural level slightly lowers the treated-minus-untreated contrast. For sample $\mathbf{x}_2$ ($M_1 = 1.50$), $\lambda_{M_1}$ is strongly negative. Pinning at this high value would raise the contrast considerably. At $\mathbf{x}_2$ the estimate of $\phi^{\mathrm{PE}}_{M_1}$ is further from the ideal model's value, $-0.17$ against $-0.24$. With the true mediator distributions the estimate is still $-0.17$, so the gap comes from the fitted MLP. The MLP is less accurate there because $m_1=1.50$ is rare in its training data.

The sign flip comes from the $M_1 M_2$ interaction in the SCM. At $M_1 = 1.50$, well above the natural level, the interaction term is larger under pinning than under free dynamics, because $M_2$ still tracks $T$ but is now multiplied by a fixed large $M_1$. Pinning therefore raises the treated-minus-untreated contrast instead of lowering it.

PW-SHAP's $\Psi_{M_2}$ changes between the two samples even though they share $m_2 = 0.70$, while PE-SHAP's $\lambda_{M_2}$ is identical, since pinning $M_2$ does not depend on the value of $M_1$. Causal Shapley reports only the direct and total indirect effects of $T$ and cannot resolve per-mediator behaviour. Despite the sharp change in the $M_1$ pathway between the two samples, Causal Shapley's values change little (Table~\ref{tab:local-decomposition-side}), and a single indirect part cannot show which pathway changed.

\subsubsection{Larger mediator sets}
\label{sec:exp-scaling}
The benchmarks have at most two mediators so that every number has an analytic reference, not because of cost. On a design with $K=10$ interacting mediators, exact enumeration of the $2^{10}$ coalitions takes seconds, and the largest error over the mediators is $0.010\pm0.003$ with the true outcome function ($0.07\pm0.02$ with a fitted MLP, whose own error dominates), against values up to $0.76$. With $K=20$, permutation sampling~\citep{castro2009polynomial,zhang2023efficient} with $1{,}000$ permutations reaches a largest error of $0.012$ (Appendix~\ref{app:scaling}).

\subsection{Real-data case study: German Credit}

The German Credit dataset~\citep{hofmann1994uci} is a UCI benchmark of $1{,}000$ loan applicants labelled as low- or high-risk, widely used in fair-ML studies of gender bias. We investigate gender-related bias in a credit-risk MLP on this dataset, adapting the illustrative causal graph of~\citet{bothmann2023causal}: \texttt{Sex} affects the prediction directly and through two parallel mediators, \texttt{Saving accounts} ($X_S$) and \texttt{Credit amount} ($X_A$). Age is a pre-treatment input that we standardise over. As for COMPAS (Section~\ref{sec:compas}), we decompose the part of the effect of sex on the predicted risk that is removed by fixing the two mediators at the values of a reference applicant. Dataset, MLP architecture, and counterfactual point are in App.~\ref{sec:real-data-setup}; results are in App.~\ref{sec:real-data-tables} (Table~\ref{tab:german-null}).

On German Credit the result is inconclusive: across the $20$ retrained models the attributions of both methods change sign and order, with or without the age adjustment, and the faithfulness check of Section~\ref{sec:compas} cannot separate the two mediators either (Table~\ref{tab:german-null}). The attributions inherit the instability of the model they explain, an MLP trained on about 500 applicants with test accuracy $0.67$ (Table~\ref{tab:german-null}), so they cannot tell whether the effect of sex on the predicted risk runs through savings or through credit amount. This is an absence of evidence, not evidence that these paths carry no effect. The practical lesson is to report path attributions with their spread over retrained models, as we do, and to read them only where that spread leaves their sign and order clear, as it does for COMPAS.

\subsection{Real-data case study: COMPAS (three mediators)}
\label{sec:compas}

The COMPAS dataset~\citep{angwin2022machine} is a ProPublica recidivism benchmark of criminal defendants, central to debates around racial bias in commercial risk-scoring tools. To demonstrate PE-SHAP's applicability to real-world fairness questions, we posit, as our own modeling assumption, the following DAG: race ($T$) is the protected attribute, age ($W$) is a pre-treatment confounder, and three criminal-history features mediate race's effect on the prediction: \texttt{priors\_count} ($M_1$), \texttt{juv\_fel\_count} ($M_2$), and \texttt{c\_charge\_degree} ($M_3$). Race and age are associated in this cohort, and we assume neither causes the other. Each mediator depends on race and age, no mediator affects another, and the mediators may share unobserved causes unrelated to race given age. The mediator structure reflects the standard fair-ML view that group differences in arrest and charging are downstream of race-correlated life history rather than direct causes of recidivism risk. Because $T$ has an observed confounder, Property~\ref{prop:cde-of-coalition-pishap} fails and we identify $\CDE_{\hat Y}(c_S)$ via the back-door g-formula on $W$. With $K=3$, PE-SHAP evaluates the portion-eliminated game on $2^3=8$ coalitions. Cohort filters, model, and counterfactual choice are in App.~\ref{sec:real-data-setup}; the full attribution table is in App.~\ref{sec:real-data-tables} (Table~\ref{tab:compas-results}).

Table~\ref{tab:compas-results} reports the path-wise decomposition of $\lambda_{M_1,M_2,M_3}$, the part of the effect of race on the predicted risk that is removed by fixing the three mediators at the reference defendant's values. Standardised over age, the effect is $\mathrm{ATE}=0.094\pm0.016$ and $\lambda_{M_1,M_2,M_3}=0.080\pm0.021$. The dominant mediator is \texttt{priors\_count}, with $\phi^{\mathrm{PE}}_{\text{priors}}=0.075\pm0.016$, about $94\%$ of $\lambda_{M_1,M_2,M_3}$ on average and the largest value in all $20$ retrained models; \texttt{juv\_fel\_count} contributes essentially zero on this DAG and \texttt{c\_charge\_degree} a small positive amount.

With the sign reversed as in Table~\ref{tab:main-results}, PW-SHAP's effect of \texttt{priors\_count}, estimated from donors matched on the other mediators within an age window, is $-\Psi_{\text{priors}}=0.091\pm0.033$ (between $0.055$ and $0.092$ under other donor rules and windows, Appendix~\ref{sec:real-data-setup}); it agrees with PE-SHAP on the dominant mediator and its sign. PW-SHAP measures the change in the coalition-conditional CATE when a mediator is added to the conditioning set; PE-SHAP averages the additional portion eliminated when that mediator is pinned, across fixing orders. PW-SHAP conditions on the reference age; PE-SHAP standardises over age. Agreement on the leading mediator does not rank the methods.

\paragraph{Sensitivity to the graph.} Our graph assumes that no mediator affects another. If instead \texttt{juv\_fel\_count} affects \texttt{priors\_count}, or \texttt{priors\_count} affects the charge degree, $\phi^{\mathrm{PE}}_{\text{priors}}$ changes by at most $0.005$, and $\lambda_{M_1,M_2,M_3}$ does not change (Table~\ref{tab:compas-sensitivity}). Each alternative needs a further assumption, stated in the table's caption. Without the age adjustment, which compares the two groups without equalising their ages, $\phi^{\mathrm{PE}}_{\text{priors}}$ is $0.056\pm0.015$ instead of $0.075\pm0.016$. In all four settings \texttt{priors\_count} comes first in every retrained model. The conclusion does not change under the two alternative links tested, and the age adjustment changes the size of the values, not their order.

\paragraph{Faithfulness.} As a check of how the model responds, we use comprehensiveness and sufficiency~\citep{deyoung2020eraser} at the reference defendant, with race set to each group. The probability of the predicted class is recomputed after the mediator ranked first is replaced by the values of other held-out defendants of the same group (comprehensiveness), or after the other two are (sufficiency). For the African-American member, replacing \texttt{priors\_count} lowers that probability by $0.055$ on average, against $0.010$ for a random ranking, and by more than random in all $20$ retrained models. Sufficiency agrees. For the Caucasian member it changes little, since two priors is typical for Caucasian defendants but well below the average for African-American ones. PE-SHAP puts \texttt{priors\_count} first in $20$ of the $20$ retrained models, and PW-SHAP in $19$. Causal Shapley, which explains one prediction, does so in $20$ for the African-American member and in $9$ for the Caucasian member (Table~\ref{tab:compas-faith}). The test measures how the prediction responds when a mediator's value is replaced, not the effect that PE-SHAP decomposes. Its outcome depends on the defendant explained, and it does not separate the methods.

\section{Conclusion}

We introduced PE-SHAP, the Shapley value of the portion-eliminated game. PE-SHAP's per-mediator Shapley values sum to the portion eliminated by fixing all mediators; when the pre-treatment inputs are independent of the mediators under the reference intervention, this total aggregates to the Natural Indirect Effect at the population level, and when a block of mediators enters the model additively and carries a single path, its value matches that path's Path-Specific Effect, both classical mediation-analysis quantities with established interpretation in epidemiology, fair-ML auditing, and policy analysis. PE-SHAP is therefore the natural choice when the practitioner's question is itself phrased in mediation terms. For the additive true response on S1, PE-SHAP divides the effect among the mediators, while PW-SHAP's per-mediator effects are zero and its path-level effect keeps the chain whole. Synthetic SCMs with known path effects validate the theoretical properties, while the German Credit and COMPAS case studies illustrate usability on real data.

\section{Limitations and future work}\label{sec:limitations}

PE-SHAP explains the model prediction $\hat{Y}$ rather than the real-world outcome $Y$, and outside the synthetic benchmarks we have no ground-truth validation. PE-SHAP does not measure which inputs the model reads: a mediator the model ignores can receive credit when fixing it changes inputs the model uses. All quantities are relative to an assumed DAG over the inputs, which the attributions cannot validate, and PE-SHAP needs the directions of the edges among mediators. Identification further assumes Markovianity and positivity (\S\ref{sec:identification}). Pinning can create input combinations that are rare in the training data, where the model extrapolates. The efficiency identity splits the average effect over the whole population when everyone's mediators are set to one sample's values. It does not give the effect of the treatment on that sample's own prediction, and its values depend on the chosen reference sample and on the choice of players. The links to mediation estimands hold only under the conditions of Theorems~\ref{thm:lambda-pse} and~\ref{thm:population-effect-nie}. The current development covers binary treatments only and is combinatorial in the number of mediator blocks ($2^K$ coalitions).

Promising extensions include continuous and multi-valued treatments, Bayesian aggregation over DAG posteriors when the graph is uncertain, and Monte-Carlo coalition sampling for scalability~\citep{zhang2023efficient}.

\newpage
\begin{ack}
This research was conducted as part of the \href{https://r-ai.co/ukraine}{RAI for Ukraine} program, led by the Center for Responsible AI at New York University in collaboration with Ukrainian Catholic University in Lviv.
The authors declare no competing interests.
\end{ack}

{
\small
\bibliographystyle{plainnat}
\bibliography{refs}
}







\newpage
\appendix
\section{Appendix}
\subsection{Glossary and notation}\label{app:glossary}
\paragraph{Acronyms.} ATE, average treatment effect; CATE, conditional average
treatment effect; C-CATE, coalition conditional ATE (Definition~\ref{def:ccate}); CDE,
controlled direct effect; NDE, natural direct effect; NIE, natural indirect effect
(the total indirect effect; Definition~\ref{def:nie}); PSE, path-specific effect; PIE,
pure indirect effect; $\mathrm{INT}_{\mathrm{ref}}$, $\mathrm{INT}_{\mathrm{med}}$,
reference and mediated interaction; PE, portion eliminated; SCM, structural causal
model; DGP, data-generating process; DAG, directed
acyclic graph; MLP, multilayer perceptron; MC, Monte Carlo; SD, standard deviation; ID
algorithm, the identification algorithm of \citet{shpitser2006identification}.
\paragraph{Notation.}
\begin{center}\small
\begin{tabular}{@{}lp{9.6cm}@{}}\toprule
$T$; $t$, $t'$ & the treatment (feature of interest); its treated and reference levels, $t=1$ and $t'=0$ in the experiments\\
$C$; $W$ & the inputs other than $T$; the pre-treatment inputs among them\\
$C_1,\dots,C_K$; $C_S$, $c_S$ & the mediator blocks, the $K$ players; the blocks in $S\subseteq[K]$ and a value for them\\
$\hat f$; $\hat Y=\hat f(T,C)$ & the model; its prediction, the quantity explained\\
$G$; $\doop(\cdot)$ & the causal DAG over the inputs; the intervention operator\\
$\CDE_{\hat Y}(c_S)$; $\lambda_S(c_S)$ & the controlled direct effect with $C_S$ pinned; the portion eliminated, $\ATE_{\hat Y}-\CDE_{\hat Y}(c_S)$ (Definition~\ref{def:pe})\\
$v^{\mathrm{PE}}(S,x)$; $\phi^{\mathrm{PE}}_j(x)$ & the game and its Shapley value at the reference sample $x$ (\S\ref{sec:game})\\
$\mathrm{all}$; $\lambda_{\mathrm{all}}$ & the set of all mediator blocks; the portion eliminated by fixing them all\\
$\Delta_t(c_S)$ & the conditional contrast, PW-SHAP's coalition-wise effect (Definition~\ref{def:ccate})\\
$\Psi_j$; $\Psi^{\mathrm{alt}}_j$; $\Psi_B$ & PW-SHAP's per-covariate, alternative and path-level effects, in their sign convention (Appendix~\ref{app:pw})\\
$d$; $N$; $R$; $J$ & the number of features; the sample size; the number of retrained models; the Monte Carlo draws per coalition\\
\bottomrule\end{tabular}\end{center}

\subsection{Definitions}\label{app:definitions}
The estimands below are illustrated with benchmark S2 of \S\ref{sec:experiments}
($T\in\{0,1\}$; parallel mediators $M_1,M_2$ that interact in the outcome; structural
equations in Appendix~\ref{app:results}), for the true outcome function
and the pins $(m_1,m_2)$: $\ATE_{\hat Y}=0.01$, $\CDE_{\hat Y}(m_1,m_2)=0.30+0.20m_1$,
$\NDE_{\hat Y}=0.30$, $\NIE_{\hat Y}=-0.29$, and the portion eliminated by fixing $M_1$
alone, $\lambda_{M_1}(m_1)=0.48-0.76m_1$.

\begin{definition}[Average treatment effect]\label{def:ate}
The mean change in the outcome when the whole population is moved from $t'$ to $t$:
\[
\ATE=\E[Y(t)]-\E[Y(t')]=\E[Y\mid\doop(T=t)]-\E[Y\mid\doop(T=t')].
\]
For the prediction on S2, $\ATE_{\hat Y}=0.01$, a near-cancellation of larger path
contributions.
\end{definition}

\begin{definition}[Conditional average treatment effect]\label{def:cate}
The average effect within the subpopulation with pre-treatment covariates $W=w$:
\[
\mathrm{CATE}(w)=\E[Y\mid\doop(T=t),W=w]-\E[Y\mid\doop(T=t'),W=w].
\]
Conditioning on a post-treatment variable instead gives a different quantity
(Definition~\ref{def:ccate}).
\end{definition}

\begin{definition}[Controlled direct effect]\label{def:cde}
The effect of $T$ when the mediator is held at $m$ by intervention, so that it can
neither respond to $T$ nor interact with it at any other value
\citep{vanderweele2009conceptual,pearl2010introduction}:
\[
\CDE(m)=\E[Y\mid\doop(T=t,M=m)]-\E[Y\mid\doop(T=t',M=m)].
\]
On S2, $\CDE_{\hat Y}(m_1,m_2)=0.30+0.20m_1$.
\end{definition}

\begin{definition}[Natural direct effect]\label{def:nde}
The effect of $T$ when the mediator keeps the value it would take under $t'$, which
differs from unit to unit \citep{lendle2013identification}:
\[
\NDE=\E[Y(t,M(t'))]-\E[Y(t',M(t'))].
\]
$Y(t,M(t'))$ is a nested counterfactual, and this $\NDE$ is the pure direct effect of
the decomposition $\ATE=\NDE+\NIE$ below. On S2, $\NDE_{\hat Y}=0.30$.
\end{definition}

\begin{definition}[Natural Indirect Effect]\label{def:nie}
The Natural Indirect Effect is the part of the treatment effect transmitted through the mediator. It holds the treatment at $t$ and varies the mediator between the values it would take under $t$ and under $t'$.
\begin{align*}
NIE = \mathbb{E}[Y \mid \mathrm{do}(T = t, M = m_t)] - \mathbb{E}[Y \mid \mathrm{do}(T = t, M = m_{t'})]
\end{align*}
\end{definition}
This is the total indirect effect, paired with the pure direct effect $\NDE$; Pearl's
natural indirect effect, $\E[Y(t',M(t))]-\E[Y(t')]$, is the other member of the
alternative pair. We use the former throughout.

\begin{definition}[Path-Specific Effect]\label{def:pse}
Let $\Pi$ be a set of directed paths from $T$ to $\hat Y$; $\hat Y$ has an edge from
every input that $\hat f$ reads. Then
\[
\PSE_\Pi=\E[\hat Y_{\Pi(t),\bar\Pi(t')}]-\E[\hat Y(t')],
\]
where $\hat Y_{\Pi(t),\bar\Pi(t')}$ is the nested
counterfactual in which the treatment is $t$ along the edges of $\Pi$ and $t'$ along
every other edge. Each node is computed from its parents in topological order: an edge
of $\Pi$ passes on the parent's value in this counterfactual ($t$ from $T$), and any
other edge passes on the parent's value under $\doop(T=t')$
\citep[Definition~9]{avin2005identifiability}. A node can thus receive $t$-values
through some edges and $t'$-values through others.
\end{definition}

\paragraph{Propensity score}
\label{def:propensity_score}
The propensity score \citep{rosenbaum1983central} measures the probability of the treatment feature \( T \) given a set of observed covariates \( X \):
\begin{align*}
    \pi(x) = P(T = 1 \mid X = x)
\end{align*}

In practice, the propensity score can be approximated by fitting a logistic regression model with \( T \) as the target variable and \( X \) as predictors.

\paragraph{Two-Way Decomposition of the Average Treatment Effect}
\label{def:two-way-decomposition}
The two-way decomposition of the ATE breaks down the total effect into two main components: the Natural Direct Effect and the Natural Indirect Effect.

Mathematically, this is expressed as:
\[
\begin{aligned}
\text{ATE} &= \mathbb{E}[Y_{1,M_1} - Y_{0,M_0}] \\
&= \mathbb{E}[(Y_{1,M_1} - Y_{1,M_0}) + (Y_{1,M_0} - Y_{0,M_0})] \\
&= \underbrace{\mathbb{E}[Y_{1,M_0} - Y_{0,M_0}]}_{\text{Natural Direct Effect (NDE)}}
+ \underbrace{\mathbb{E}[Y_{1,M_1} - Y_{1,M_0}]}_{\text{Natural Indirect Effect (NIE)}}.
\end{aligned}
\]

\paragraph{Four-way decomposition of the average treatment effect}
\label{def:four-way-decomposition}
For a mediator $M$ with reference level $m^\ast$, \citet{vanderweele2014unification}
write the total effect as four terms,
\[
\begin{aligned}
\ATE &= \underbrace{\E[Y_{1,m^\ast}-Y_{0,m^\ast}]}_{\CDE(m^\ast)}
+\underbrace{\E[(Y_{1,M_0}-Y_{0,M_0})-(Y_{1,m^\ast}-Y_{0,m^\ast})]}_{\text{reference interaction }\mathrm{INT}_{\mathrm{ref}}(m^\ast)}\\
&\quad+\underbrace{\E[(Y_{1,M_1}-Y_{1,M_0})-(Y_{0,M_1}-Y_{0,M_0})]}_{\text{mediated interaction }\mathrm{INT}_{\mathrm{med}}}
+\underbrace{\E[Y_{0,M_1}-Y_{0,M_0}]}_{\text{pure indirect effect }\mathrm{PIE}},
\end{aligned}
\]
where $Y_{t,m}$ is the outcome under $\doop(T=t,M=m)$, $Y_{t,M_{t'}}$ the nested
counterfactual with the mediator at its value $M_{t'}$ under $t'$, and the levels are
written $t=1$, $t'=0$. Grouping the terms gives the two decompositions used in this paper:
$\NDE=\CDE(m^\ast)+\mathrm{INT}_{\mathrm{ref}}(m^\ast)$ and
$\NIE=\mathrm{INT}_{\mathrm{med}}+\mathrm{PIE}$, the three-way decomposition with the
reference interaction inside the natural direct effect; and the portion eliminated,
\[
\lambda(m^\ast)=\ATE-\CDE(m^\ast)=\mathrm{INT}_{\mathrm{ref}}(m^\ast)+\mathrm{INT}_{\mathrm{med}}+\mathrm{PIE}.
\]
The reference interaction depends on $m^\ast$. For the set of all mediators it averages
to zero over $P(m\mid\doop(T=t'))$ under the condition of
Theorem~\ref{thm:population-effect-nie}, by Lemma~\ref{lem:nde}. For a sub-coalition
that leaves a parent of a pinned mediator free it need not: on the chain
$T\to M_1\to M_2\to\hat Y$ with a model containing a $TM_1M_2$ term,
$\int\CDE_{\hat Y}(m_2)\,dP(m_2\mid\doop(t'))\neq
\E[\hat f(t,M_1(t),M_2(t'))-\hat f(t',M_1(t'),M_2(t'))]$, because $M_2(t')$ and
$M_1(t)$ share the noise of $M_1$.

\paragraph{Back-door criterion, g-formula and do-calculus}
\label{thm:backdoor}
A set $\mathbf Z$ satisfies the \emph{back-door criterion} for $(X,Y)$ if it contains no
descendants of $X$ and blocks every path between $X$ and $Y$ that has an arrow into
$X$; then $P(y\mid\doop(x))=\sum_{\mathbf z}P(y\mid x,\mathbf z)P(\mathbf z)$. In a
Markovian model with density $\prod_V p(v\mid\mathrm{pa}(V))$, the \emph{truncated
factorisation} (g-formula) gives, for an intervention on a set $A$,
$p(v_{\setminus A}\mid\doop(a))=\prod_{V\notin A}p(v\mid\mathrm{pa}(V))$ with the
parents in $A$ fixed at $a$; every PE-SHAP coalition value in this paper is computed from it
(\S\ref{sec:identification}). $G_{\overline X}$ denotes the graph with the edges into
$X$ removed and $G_{\underline X}$ the graph with the edges out of $X$ removed.

\subsection{Proofs and Derivations}\label{app:proofs}
\subsubsection{Proof of Property~\ref{prop:cde-of-coalition-pishap}}
\label{prop:cde-of-coalition-pishap-proof}
\begin{proof}
Let $C_S\neq\emptyset$. We show $\E[\hat Y\mid\doop(t,c_S)]=\E[\hat Y\mid t,c_S]$ for
both arms, wherever $p(t,c_S)>0$; subtracting the arms gives
$\CDE_{\hat Y}(c_S)=\Delta_t(c_S)$. First, $T$ has no parents: a parent of $T$ would be
an ancestor of $C_S$, hence by (ii) a member of $C_S$, hence a descendant of $T$, which
is impossible in a DAG. Since $G$ is Markovian, the rules of the do-calculus apply to
$G$, with $\hat Y$ added as a child of its inputs.

\paragraph{Step (1): $\doop(C_S=c_S)$ becomes conditioning.} By Rule 2 of the
do-calculus \citep{pearl2009causality}, $\E[\hat Y\mid\doop(t,c_S)]=\E[\hat Y\mid\doop(t),c_S]$ if
$\hat Y\indep C_S\mid T$ in $G_{\overline{T},\underline{C_S}}$, the graph without arrows
into $T$ and out of $C_S$. Take any path from $C_S$ to $\hat Y$ in this graph and let $C$
be its last vertex in $C_S$. The path leaves $C$ through an arrow into $C$, from a
parent of $C$; by (ii) that parent is in $\{T\}\cup C_S$ and, not being in $C_S$, it is
$T$. No arrow enters $T$ in this graph, so $T$ is not a collider on the path; it is
conditioned on, so the path is blocked.

\paragraph{Step (2): $\doop(T=t)$ becomes conditioning.} By Rule 2,
$\E[\hat Y\mid\doop(t),c_S]=\E[\hat Y\mid t,c_S]$ if $\hat Y\indep T\mid C_S$ in
$G_{\underline T}$, the graph without arrows out of $T$. Since $T$ has no parents, it has
no edges at all in $G_{\underline T}$, and the independence holds trivially. In
particular, conditioning on $C_S$, which consists of descendants of $T$, cannot open a
path from $T$ to $\hat Y$ at a collider.

For the empty coalition the claim is $\Delta_t(c_\emptyset)=\ATE_{\hat Y}$, which follows
from the second half of (i) by the back-door criterion with the empty adjustment set.
\end{proof}

\subsubsection{Proof of Lemma~\ref{lem:nde} and Theorem~\ref{thm:population-effect-nie}}
\label{thm:population-effect-nie-proof}
\begin{proof}
Write $\mathbf C$ for $\mathbf C_{\mathrm{all}}$ and $\mathbf C(t')$ for the values the mediators
would take under $\doop(T=t')$. Setting $T$ or the mediators does not change $W$, since
$W$ is not a descendant of $T$. Let
\[
D(c,w)=\hat f(t,c,w)-\hat f(t',c,w)
\]
be the change in the prediction when only $T$ is switched.

\emph{Cross-world independence.} With $T$ and the mediators set by hand to $t$ and $c$,
the prediction is $\hat f(t,c,W)$, a fixed function of $W$. Once $W$ is known it is a
known number, so it cannot depend on $\mathbf C(t')$.

\emph{Two averages of $D$.} The controlled direct effect pins the mediators at $c$ for
everyone, so $W$ is averaged on its own: $\CDE_{\hat Y}(c)=\E[D(c,W)]$. The natural
direct effect sets each unit's mediators to its own values $\mathbf C(t')$; in its second
term, where $T=t'$, they take these values anyway. Hence
$\NDE_{\hat Y}=\E[D(\mathbf C(t'),W)]$: each unit keeps its own pair $(\mathbf C(t'),W)$,
which has the law of $(\mathbf C,W)$ under $\doop(T=t')$.

\emph{Lemma.} Under $\doop(T=t')$, let $P(w\mid c)$ be the law of $W$ given $\mathbf C=c$.
Averaging first over $W$ given $\mathbf C=c$, then over $c$, gives
\[
\NDE_{\hat Y}=\int\Big(\int D(c,w)\,dP(w\mid c)\Big)\,dP(c\mid\doop(t')).
\]
The inner integral averages $D$ over the values of $W$ that occur together with
$\mathbf C=c$. If $\mathbf C$ and $W$ are independent under $\doop(T=t')$, then
$P(w\mid c)=P(w)$, the law of $W$, which interventions on $T$ do not change. The inner
integral becomes $\int D(c,w)\,dP(w)=\E[D(c,W)]=\CDE_{\hat Y}(c)$, so
\[
\NDE_{\hat Y}=\int\CDE_{\hat Y}(c)\,dP(c\mid\doop(t')).
\]

\emph{Theorem.} By the two-way decomposition, $\NIE_{\hat Y}=\ATE_{\hat Y}-\NDE_{\hat Y}$, so by
the lemma
\[
\NIE_{\hat Y}=\int(\ATE_{\hat Y}-\CDE_{\hat Y}(c))\,dP(c\mid\doop(t'))
=\int\lambda_{\mathbf C}(c)\,dP(c\mid\doop(t')).
\]

\emph{When the independence holds.} If every ancestor of a mediator is $T$ or a mediator
and $G$ has no hidden common causes, then under $\doop(T=t')$ the mediators depend only on
the mediators' noise terms, which are independent of those that determine $W$.
\end{proof}

\subsubsection{Proof of Theorem~\ref{thm:lambda-pse}}\label{app:proof-lambda-pse}

\begin{proof}
Let $\mathbf{W}$ denote all parents of $\hat{Y}$ not in
$\{T\} \cup C_\pi$. Under additive separability,
the model can be written as
\begin{align*}
\hat{Y} = g(T, \mathbf{W}) + h(C_\pi).
\end{align*}
Here, $g$ collects all influences on $\hat{Y}$ except through
$C_\pi$, and $h$ captures the contribution of
$C_\pi$ alone. Define
\begin{align*}
\Delta_g
&:= \mathbb{E}[g(t, \mathbf{W}(t))]
 - \mathbb{E}[g(t', \mathbf{W}(t'))], \\
\Delta_h
&:= \mathbb{E}[h(C_\pi(t))]
 - \mathbb{E}[h(C_\pi(t'))].
\end{align*}
We show $\lambda_\pi = \Delta_h = \PSE_\pi$.

\medskip
\noindent\textbf{Step 1.}
Under $\mathrm{do}(T{=}t)$,
\begin{align*}
\mathbb{E}[\hat{Y} \mid \mathrm{do}(T{=}t)]
&= \mathbb{E}[g(t, \mathbf{W}(t))]
 + \mathbb{E}[h(C_\pi(t))].
\end{align*}
Analogously for $t'$, hence
\begin{align*}
\ATE_{\hat{Y}}
&= \mathbb{E}[\hat{Y} \mid \mathrm{do}(T{=}t)]
 - \mathbb{E}[\hat{Y} \mid \mathrm{do}(T{=}t')] \\
&= \Delta_g + \Delta_h.
\end{align*}

\medskip
\noindent\textbf{Step 2.}
By the non-ancestor assumption ($C_\pi$ contains no ancestor of $\mathbf{W}$), $\mathbf{W}$ is d-separated from $C_\pi$ given $T$ once the edges into $T$ and $C_\pi$ are removed, so by Rule 3 of do-calculus the distribution of $\mathbf{W}$ under $\mathrm{do}(T,C_\pi)$ coincides with its distribution under $\mathrm{do}(T)$. Hence
\begin{align*}
\mathbb{E}[\hat{Y} \mid \mathrm{do}(T{=}t,\,C_\pi{=}c_\pi)]
&= \mathbb{E}[g(t, \mathbf{W}(t))]
 + h(c_\pi),
\end{align*}
and analogously for $t'$. The $h$-term is identical under $t$ and $t'$ and cancels in the difference, giving
\begin{align*}
\CDE_{\hat{Y}}(c_\pi) = \Delta_g.
\end{align*}

\medskip
\noindent\textbf{Step 3.}
\begin{align*}
\lambda_\pi(c_\pi)  = \ATE_{\hat{Y}} - \CDE_{\hat{Y}}(c_\pi) = (\Delta_g + \Delta_h) - \Delta_g = \Delta_h.
\end{align*}

\medskip
\noindent\textbf{Step 4.}
The path-specific effect is
\begin{align*}
\PSE_\pi
&= \mathbb{E}[\hat{Y}_{\pi(t),\bar{\pi}(t')}]
 - \mathbb{E}[\hat{Y}_{\pi(t'),\bar{\pi}(t')}].
\end{align*}
By the non-ancestor assumption, no path from $T$ to $\mathbf{W}$ uses an edge of $\pi$ (every such edge enters a node of $C_\pi$ or $\hat Y$), so $\mathbf{W}$ and the direct input $T$ of $g$ take their values under $t'$ in both terms, and the $g$-component cancels. By path exclusivity, every directed route from $T$ to a mediator on $\pi$ is the prefix of $\pi$ that ends there: any other route, followed by the suffix of $\pi$ to $\hat Y$, would be a second directed path through a node of $C_\pi$. Induction along $\pi$ therefore gives these mediators their values under $T=t$ in the first term, while their parents unaffected by $T$ take the same values in both terms; so the $h$-component is $\mathbb{E}[h(C_\pi(t))]$ in the first term and $\mathbb{E}[h(C_\pi(t'))]$ in the second. Hence
\begin{align*}
\PSE_\pi = \Delta_h.
\end{align*}

\medskip
\noindent
Combining the results,
\begin{align*}
\lambda_\pi(c_\pi) = \Delta_h = \PSE_\pi.
\end{align*}
\end{proof}

\subsubsection{Shapley axioms}\label{app:peshap-shapley}
For a game $v$ on players $[K]$ with $v(\emptyset)=0$, the Shapley value satisfies:
\begin{itemize}
\item \emph{efficiency}: $\sum_j\phi_j=v([K])$;
\item \emph{dummy player}: $\phi_j=0$ if $v(S\cup\{j\})=v(S)$ for all
$S\subseteq[K]\setminus\{j\}$;
\item \emph{symmetry}: $\phi_j=\phi_k$ if $v(S\cup\{j\})=v(S\cup\{k\})$ for all
$S\subseteq[K]\setminus\{j,k\}$;
\item \emph{additivity}: $\phi_j(v+w)=\phi_j(v)+\phi_j(w)$ for games $v,w$ on the same
players.
\end{itemize}
It is the unique allocation rule on this class of games with these four properties
\citep{shapley1951notes}; uniqueness is a property of the rule over all games, not of the
values of one game. $\phi^{\mathrm{PE}}$ is its value on the game $v^{\mathrm{PE}}$ of
\eqref{eq:pe-game}, so the four properties hold at the level of the estimand, whatever
the identification strategy.

\emph{Efficiency.} In every order of the players the contributions telescope to
$v([K])-v(\emptyset)=v([K])$; $\phi_j$ averages the contribution of $j$ over orders, so
$\sum_j\phi_j=v([K])$.

\emph{Dummy player.} Every term of \eqref{eq:peshap-shapley} for $j$ is zero.

\emph{Additivity.} Each term of \eqref{eq:peshap-shapley} is linear in $v$.

\emph{Symmetry.} The hypothesis covers only the coalitions that contain neither $j$ nor
$k$. Write $w(s)=s!\,(K-s-1)!/K!$ and split the sum defining $\phi_j$ by whether
$k\in S$. For $S\not\ni k$, the term $w(|S|)[v(S\cup\{j\})-v(S)]$ equals the
term of $\phi_k$ for the same $S$, by hypothesis. For $S=S'\cup\{k\}$ with
$S'\subseteq[K]\setminus\{j,k\}$, the term
$w(|S'|+1)[v(S'\cup\{j,k\})-v(S'\cup\{k\})]$ equals the term of $\phi_k$ at
$S'\cup\{j\}$, namely $w(|S'|+1)[v(S'\cup\{j,k\})-v(S'\cup\{j\})]$, again by hypothesis.
The terms match one to one, so $\phi_j=\phi_k$.

\subsection{Worked examples}\label{app:examples}

\subsubsection{Chain Mediation: Derivations}
\label{sec:chain-mediation-proof}

Consider the causal structure
\[
T \to M_1 \to M_2 \to Y, \quad T \to Y,
\]
with linear structural equations, and let \( f \) be a predictive model such that
\( \hat{Y} = f(T, M_1, M_2) \) coincides with the conditional mean of the true outcome
\( Y \), i.e., it recovers the underlying causal mechanism.
\begin{align*}
M_1 &= a_1 T + U_1, \\
M_2 &= a_2 M_1 + U_2, \\
\hat{Y} &= f(T, M_1, M_2) = b_1 T + b_2 M_2
\end{align*}
where $U_1, U_2$ are independent with zero mean.

Substituting the structural equations into $\hat{Y}$ and taking expectations, we obtain
\begin{align*}
\E[\hat Y\mid\doop(T)] &= b_1 T + b_2 (a_2 a_1 T) = (b_1 + a_1 a_2 b_2) T,
\end{align*}
which immediately yields $\text{ATE} = b_1 + a_1 a_2 b_2$.

To isolate the direct effect, fix $M_1 = 0$. Then $M_2 = U_2$ becomes independent of $T$, and
\begin{align*}
\text{CDE}(M_1=0) = \E[\hat{Y} \mid \doop(T = 1, M_1 = 0)] - \E[\hat{Y} \mid \doop(T = 0, M_1 = 0)] = b_1.
\end{align*}
The portion eliminated by fixing $M_1$ is therefore
\begin{align*}
\lambda_{M_1}(0) = \text{ATE} - \text{CDE}(M_1 = 0) = (b_1 + a_1 a_2 b_2) - b_1 = a_1 a_2 b_2.
\end{align*}
Fixing $M_2$, or both mediators, also gives $\text{CDE}=b_1$, so every non-empty
coalition has the value $a_1a_2b_2$ and the Shapley value splits it equally:
\[
\phi^{\mathrm{PE}}_{M_1}=\phi^{\mathrm{PE}}_{M_2}=\tfrac12a_1a_2b_2,
\]
that is $0.28$ each on S1, while the chain taken as one block receives the whole
$a_1a_2b_2=0.56$. These are two resolutions of one path, not two paths; which is
reported is part of the choice of players (\S\ref{sec:game}).

For PW-SHAP, consider
\begin{align*}
\Psi_{T \rightarrow M_1 \rightarrow \hat{Y}} = \Delta_t(M_1=0, M_2=0) - \Delta_t(M_2=0).
\end{align*}
Since conditioning on $M_2=0$ already blocks the influence of $M_1$, we have
\begin{align*}
\mathbb{E}[\hat{Y} \mid T, M_1=0, M_2=0] = b_1 T, \quad
\mathbb{E}[\hat{Y} \mid T, M_2=0] = b_1 T,
\end{align*}
which implies $\Psi_{T \to M_1 \to \hat{Y}} = 0$. Likewise $\Delta_t(M_1=0)=b_1$, since
$M_2$ depends on $T$ only through $M_1$, so
$\Psi_{T\to M_2\to\hat Y}=\Delta_t(M_1=0,M_2=0)-\Delta_t(M_1=0)=0$; the same holds at any
other values of the mediators. Both per-mediator values are zero, but the effect is not
lost: PW-SHAP's path-level effect of the chain (their Suppl.~G),
\begin{align*}
\Delta_t(M_1=0, M_2=0)-\Delta_t(c_\emptyset) = b_1-(b_1+a_1a_2b_2) = -a_1a_2b_2,
\end{align*}
is the whole portion with the sign reversed (Proposition~\ref{prop:pw-pe-app}(c)).
PW-SHAP keeps the chain's effect but does not split it between $M_1$ and $M_2$.

\subsubsection{Parallel Mediators with Interaction: Derivations}
\label{sec:parallel-mediation-proof}

\paragraph{Setting.}
Consider the causal structure
\[
T \to M_1 \to Y, \quad T \to M_2 \to Y, \quad T \to Y,
\]
with linear structural equations and a predictive model $\hat{Y} = f(T, M_1, M_2)$ that recovers the true mechanism:
\begin{align*}
M_1 &= \alpha_1 T + U_1, \\
M_2 &= \alpha_2 T + U_2, \\
\hat{Y} &= \beta_1 T + \beta_2 M_1 + \beta_3 M_2 + \beta_4 M_1 T + \beta_5 M_1 M_2,
\end{align*}
where $U_1, U_2$ are independent zero-mean noise terms.

\paragraph{ATE.}
Substituting the structural equations into $\hat Y$, taking expectations and using
$T^2 = T$ for binary $T$:
\begin{align*}
\E[\hat Y\mid\doop(T)] &= \beta_1 T + \alpha_1(\beta_2 + \beta_4) T + \alpha_2 \beta_3 T + \alpha_1 \alpha_2 \beta_5 T, \\
\text{ATE} &= \beta_1 + \alpha_1(\beta_2 + \beta_4) + \alpha_2 \beta_3 + \alpha_1 \alpha_2 \beta_5.
\end{align*}

\paragraph{PE-SHAP.}
Fixing $M_1 = m_1$, so that $M_2 = \alpha_2 T + U_2$ still responds to $T$:
\begin{align*}
\E[\hat Y\mid\doop(T,M_1=m_1)] &= \beta_1 T + \beta_2 m_1 + \beta_3 \alpha_2 T + \beta_4 m_1 T + \beta_5 m_1 \alpha_2 T, \\
\text{CDE}(m_1) &= \beta_1 + \alpha_2 \beta_3 + (\beta_4 + \alpha_2 \beta_5) m_1, \\
\lambda_{M_1}(m_1)
&= \text{ATE} - \text{CDE}(m_1)
= \alpha_1(\beta_2 + \beta_4 + \alpha_2 \beta_5) - (\beta_4 + \alpha_2 \beta_5) m_1.
\end{align*}
In the same way, fixing $M_2 = m_2$, or both mediators, gives
\begin{align*}
\lambda_{M_2}(m_2) &= \alpha_2(\beta_3 + \alpha_1 \beta_5) - \alpha_1 \beta_5 m_2, \\
\lambda_{M_1,M_2}(m_1,m_2) &= \alpha_1(\beta_2 + \beta_4) + \alpha_2 \beta_3 + \alpha_1 \alpha_2 \beta_5 - \beta_4 m_1.
\end{align*}

\paragraph{PW-SHAP.}
For the $T \to M_1 \to \hat{Y}$ path:
\begin{align*}
\Delta_t(m_1, m_2) &= \beta_1 + \beta_4 m_1, \\
\Delta_t(m_2) &= \beta_1 + \alpha_1(\beta_2 + \beta_4) + \alpha_1 \beta_5 m_2, \\
\Psi_{T \to M_1 \to \hat{Y}}(m)
&= \Delta_t(m_1, m_2) - \Delta_t(m_2)
= \beta_4 m_1 - \alpha_1(\beta_2 + \beta_4) - \alpha_1 \beta_5 m_2,
\end{align*}
and in the same way
$\Psi_{T\to M_2\to\hat Y}(m)=\Delta_t(m_1,m_2)-\Delta_t(m_1)=-\alpha_2(\beta_3+\beta_5m_1)$.
By Proposition~\ref{prop:pw-pe}, $-\Psi_{T\to M_j\to\hat Y}$ is the contribution of $M_j$
fixed last.

\paragraph{Shapley aggregation of path-level effects.}
The mediator set is $\mathbf{C}_{\mathrm{all}} = \{M_1, M_2\}$. At the zero reference
the portion-eliminated game is
\begin{align*}
v(\varnothing) &= 0, \\
v(\{M_1\}) &= \alpha_1(\beta_2 + \beta_4 + \alpha_2 \beta_5), \\
v(\{M_2\}) &= \alpha_2(\beta_3 + \alpha_1 \beta_5), \\
v(\{M_1, M_2\}) &= \alpha_1(\beta_2 + \beta_4) + \alpha_2 \beta_3 + \alpha_1 \alpha_2 \beta_5.
\end{align*}
The raw path-level effects overcount the portion eliminated by fixing both mediators:
\begin{align*}
\lambda_{M_1} + \lambda_{M_2}
= v(\{M_1\}) + v(\{M_2\})
= \underbrace{\alpha_1(\beta_2 + \beta_4) + \alpha_2 \beta_3 + \alpha_1 \alpha_2 \beta_5}_{v(\{M_1,M_2\})} + \underbrace{\alpha_1 \alpha_2 \beta_5}_{\text{overcounting}}.
\end{align*}
The interaction term $\alpha_1 \alpha_2 \beta_5$ is counted once in $v(\{M_1\})$ and once in $v(\{M_2\})$, since blocking either mediator removes it. When $\beta_5 = 0$ the overcounting vanishes.

With $K = 2$, the Shapley formula gives
\begin{align*}
\phi_1^{\mathrm{PE}} &= \alpha_1\Big(\beta_2 + \beta_4 + \tfrac{1}{2}\alpha_2 \beta_5\Big), \\
\phi_2^{\mathrm{PE}} &= \alpha_2\Big(\beta_3 + \tfrac{1}{2}\alpha_1 \beta_5\Big), \\
\phi_1^{\mathrm{PE}} + \phi_2^{\mathrm{PE}} &= v(\{M_1, M_2\}). \quad \checkmark
\end{align*}

\paragraph{Causal Shapley (no-interaction variant).}
For Causal Shapley we set $\beta_4 = \beta_5 = 0$, so the model reduces to
$\hat{Y} = \beta_1 T + \beta_2 M_1 + \beta_3 M_2$. Write $\bar p=\E[T]$; then
$\E[M_j]=\alpha_j\bar p$, while $\E[M_j\mid\doop(T=t)]=\alpha_jt$. The indirect part of
$T$'s contribution when it joins a coalition is the change in the expected prediction,
with $T=t$ in the model, caused by the change in the law of the free inputs under
$\doop(T=t)$ \citep{heskes2020causal}:
\begin{align*}
\phi_{T, \varnothing}^{f, \text{indirect}}
&= \mathbb{E}\!\left[ f(t, M_1, M_2) \mid \mathrm{do}(T = t) \right]
- \mathbb{E}\!\left[ f(t, M_1, M_2) \right] \\
&= (\beta_2 \alpha_1 + \beta_3 \alpha_2)(t-\bar p), \\
\phi_{T, \{M_1\}}^{f, \text{indirect}}
&= \mathbb{E}\!\left[ f(t, m_1, M_2) \mid \mathrm{do}(T = t, M_1 = m_1) \right]
- \mathbb{E}\!\left[ f(t, m_1, M_2) \mid \mathrm{do}(M_1 = m_1) \right] \\
&= \beta_3 \alpha_2(t-\bar p), \\
\phi_{T, \{M_2\}}^{f, \text{indirect}}
&= \mathbb{E}\!\left[ f(t, M_1, m_2) \mid \mathrm{do}(T = t, M_2 = m_2) \right]
- \mathbb{E}\!\left[ f(t, M_1, m_2) \mid \mathrm{do}(M_2 = m_2) \right] \\
&= \beta_2 \alpha_1(t-\bar p), \\
\phi_{T, \{M_1, M_2\}}^{f, \text{indirect}}
&= f(t, m_1, m_2) - \mathbb{E}\!\left[ f(t, m_1, m_2) \mid \mathrm{do}(M_1 = m_1, M_2 = m_2) \right]
= 0, \\
\phi^{\text{indirect}}_{T}
&= \tfrac{1}{3}\, \phi_{T, \varnothing}^{f, \text{indirect}}
+ \tfrac{1}{6}\, \phi_{T, \{M_1\}}^{f, \text{indirect}}
+ \tfrac{1}{6}\, \phi_{T, \{M_2\}}^{f, \text{indirect}}
+ \tfrac{1}{3}\, \phi_{T, \{M_1, M_2\}}^{f, \text{indirect}}
= \frac{\beta_2 \alpha_1 + \beta_3 \alpha_2}{2}\,(t-\bar p).
\end{align*}
The factor $t-\bar p$, equal to $\pm\tfrac12$ on S2, is the deviation of the explained
sample's treatment from its mean; the direct part is $\beta_1(t-\bar p)$ in every
coalition. With interactions the values depend on the pins; exact values for S1--S3 are
given in brackets in Table~\ref{tab:causal-shapley}.

\subsubsection{Parallel mediators with pairwise interactions}\label{app:kdesign}
Consider $K$ parallel mediators,
\begin{align*}
M_k &= \alpha_k T + U_k, \quad k = 1, \dots, K, \\
\hat Y &= \beta_0 T + \sum_k \beta_k M_k + \sum_{k<l} \gamma_{kl} M_k M_l.
\end{align*}
Pinning the mediators in $S$ at zero leaves the others responding to $T$, and
\[
v(S)=\sum_{k\in S}\alpha_k\beta_k+\sum_{k<l}\gamma_{kl}\alpha_k\alpha_l\,
\mathbf 1\{S\cap\{k,l\}\neq\emptyset\}.
\]
Each pairwise term is removed by pinning either of its two mediators, and the Shapley
value divides it equally between them:
\[
\phi^{\mathrm{PE}}_k=\alpha_k\beta_k+\tfrac12\sum_{l\neq k}\gamma_{kl}\alpha_k\alpha_l.
\]
This is the closed form used for the designs with 10 and 20 mediators in
\S\ref{sec:experiments}.

\subsubsection{A shared mediator}\label{app:shared}
Consider the causal structure
\[
T \to A \to M \to \hat Y, \quad T \to B \to M \to \hat Y, \quad T \to \hat Y,
\]
with
\begin{align*}
A &= \alpha T + U_A, \qquad B = \beta T + U_B, \\
M &= aA + bB + U_M, \\
\hat Y &= \delta T + \gamma M.
\end{align*}
The two paths share the mediator $M$, so no partition of the mediators into disjoint
paths exists. With the three nodes as players and $p=\gamma a\alpha$, $q=\gamma b\beta$,
the game is
\begin{align*}
v(\{A\}) &= p, \qquad v(\{B\}) = q, \qquad v(\{A,B\}) = p+q, \\
v(S) &= p+q \quad\text{for every } S \ni M,
\end{align*}
since pinning $M$ removes everything that reaches $\hat Y$ through it. The Shapley
values are
\[
\phi^{\mathrm{PE}}_A=\tfrac12p,\qquad \phi^{\mathrm{PE}}_B=\tfrac12q,\qquad
\phi^{\mathrm{PE}}_M=\tfrac12(p+q).
\]
The node game is efficient and gives the shared mediator half of the total and each
upstream node half of its own route; it does not return the two path effects $p$ and
$q$ separately. A per-path reading would need a disjoint blocking, which here cannot
separate the paths because every block that contains $M$ blocks both, or a separate
game on the overlapping groups $\{A,M\}$ and $\{B,M\}$, which we do not develop.

\subsection{Relationship to PW-SHAP}\label{app:pw}

PW-SHAP \citep{ter2023pwshap} and PE-SHAP both start from the treated-versus-untreated
contrast with some mediators fixed. PW-SHAP fixes them by conditioning, PE-SHAP by
intervening. The two are not the same in general, but they coincide when the fixed set
is \emph{closed}, that is, when no mediator in it has a parent among the mediators
outside it (Property~\ref{prop:cde-of-coalition-pishap}, and Lemma~\ref{lem:closed}
below with pre-treatment inputs). This section shows how PW-SHAP's effects sit inside
the PE game (Appendix~\ref{app:pw-defs}) and says when PW-SHAP's effect of a mediator is zero (Appendix~\ref{app:pw-zero}). PW-SHAP's effects are shown with the sign reversed
throughout, so that all quantities are ``effect removed''.

Let $W$ be the pre-treatment inputs and $x=(\tau,w,c)$ a sample. For a set $S$ of
mediators write
\begin{align*}
\Delta_t(c_S,w)&=\E[\hat Y\mid T=t,C_S=c_S,W=w]-\E[\hat Y\mid T=t',C_S=c_S,W=w],\\
\CDE_{\hat Y}(c_S\mid w)&=\E[\hat Y\mid\doop(T=t,C_S=c_S),W=w]-\E[\hat Y\mid\doop(T=t',C_S=c_S),W=w],
\end{align*}
and let $v^{\mathrm{PE}}_w(S)=\CDE_{\hat Y}(c_\emptyset\mid w)-\CDE_{\hat Y}(c_S\mid w)$ be
the PE game given $W=w$. The game of \S\ref{sec:game} is its average over $W$. Without
pre-treatment inputs the two coincide, and $\Delta_t(c_S,w)$ is the C-CATE of
Definition~\ref{def:ccate}.

\begin{lemma}[Closed coalitions]\label{lem:closed}
Let $G$ be Markovian over the inputs and let $S$ be a closed set of mediators. Then
$\Delta_t(c_S,w)=\CDE_{\hat Y}(c_S\mid w)$ wherever $(w,c_S)$ has positive density in
both arms.
\end{lemma}
\begin{proof}
Fix $W=w$: the pre-treatment inputs become constants and the remaining noise terms stay
independent. In this model $T$ has no parents, since its parents are pre-treatment
inputs, and because $S$ is closed every ancestor of $C_S$ is $T$ or in $C_S$. Both
conditions of Property~\ref{prop:cde-of-coalition-pishap} hold, and it gives the claim.
\end{proof}

\subsubsection{PW-SHAP's effects as slices of the PE game}\label{app:pw-defs}
$\Delta_t(c_S,w)$ is PW-SHAP's coalition-wise effect (their Definition~3.1) for the
coalition of covariates $S\cup W$. Their paper defines three effects from such contrasts:
\begin{align*}
\Psi_j(c,w)&=\Delta_t(c,w)-\Delta_t(c_{-j},w) &&\text{main effect (their Def.~3.2)},\\
\Psi^{\mathrm{alt}}_j(c_j)&=\Delta_t(c_j)-\Delta_t(c_\emptyset) &&\text{alternative, dependent mediators (their Suppl.~F.2)},\\
\Psi_B(c,w)&=\Delta_t(c,w)-\Delta_t(c_{-B},w) &&\text{path-level, nodes $B$ of a path (their Suppl.~G)}.
\end{align*}
The main and path-level effects condition on all other covariates, pre-treatment ones
included; the alternative conditions on $C_j$ alone.

\begin{proposition}\label{prop:pw-pe-app}
Let $G$ be Markovian over the inputs and fix a sample $(w,c)$ with positive density in
both arms.
\begin{enumerate}
\item[(a)] If $C_j$ is not a parent of another mediator, then
$-\Psi_j(c,w)=v^{\mathrm{PE}}_w(\mathrm{all})-v^{\mathrm{PE}}_w(\mathrm{all}\setminus\{j\})$.
\item[(b)] If $C_j$ has no parent among the mediators, then
$\Delta_t(c_\emptyset,w)-\Delta_t(c_j,w)=v^{\mathrm{PE}}_w(\{j\})$. Without pre-treatment
inputs the left-hand side is $-\Psi^{\mathrm{alt}}_j(c_j)$.
\item[(c)] If no mediator outside a block $B$ has a parent in $B$, then
$-\Psi_B(c,w)=v^{\mathrm{PE}}_w(\mathrm{all})-v^{\mathrm{PE}}_w(\mathrm{all}\setminus B)$.
\end{enumerate}
\end{proposition}
\begin{proof}
Each condition says that the coalition entering besides $\emptyset$ and $\mathrm{all}$,
namely $\mathrm{all}\setminus\{j\}$ in (a), $\{j\}$ in (b) and $\mathrm{all}\setminus B$
in (c), is closed; $\emptyset$ and $\mathrm{all}$ are always closed. By
Lemma~\ref{lem:closed}, $\Delta_t(c_S,w)=\CDE_{\hat Y}(c_S\mid w)$ for all these $S$. Then,
for (a),
$-\Psi_j=\Delta_t(c_{-j},w)-\Delta_t(c,w)
=[\CDE(c_\emptyset\mid w)-\CDE(c\mid w)]-[\CDE(c_\emptyset\mid w)-\CDE(c_{-j}\mid w)]$,
and (c) is the same with $B$ in place of $j$. For (b),
$\Delta_t(c_\emptyset,w)-\Delta_t(c_j,w)=\CDE(c_\emptyset\mid w)-\CDE(c_j\mid w)$.
\end{proof}

In words: under these conditions PW-SHAP's main effect is the contribution of $C_j$ fixed
last, its alternative the contribution of $C_j$ fixed first when there are no pre-treatment inputs, and its path-level effect
the contribution of the path $B$ fixed last, while PE-SHAP averages the contribution of
$C_j$ over all orders of fixing.

\subsubsection{When PW-SHAP's effect is zero}\label{app:pw-zero}
\begin{lemma}\label{lem:pw-zero}
Let $M$ be a mediator and $D$ the other covariates, $\hat Y=\hat f(T,M,D)$, and let
$(m,d)$ range over values with positive density in both arms, where $\Psi_M$ is defined.
(a) If $\hat f(\tau,m,d)$ does not depend on $m$, then $\Psi_M\equiv0$.
(b) Let $f^\star(\tau,m,d)=\E[Y\mid T=\tau,M=m,D=d]$ for an outcome $Y$. If $Y$ is
d-separated from $M$ by $\{T\}\cup D$, in particular if the graph over the inputs and $Y$
is Markovian, $\mathrm{Pa}(Y)\subseteq\{T\}\cup D$ and no input is a descendant of $Y$,
then $f^\star$ does not depend on $m$, and (a) applies to $\hat f=f^\star$.
(c) If $M\indep T\mid D$, then $\E[\Psi_M(M,d)\mid D=d]=0$ for every $\hat f$
\citep[Property~3.2]{ter2023pwshap}, and $\Psi_M\equiv0$ if moreover
$\hat f(\tau,m,d)=a(\tau,d)+b(m,d)$.
\end{lemma}
\begin{proof}
For any $\hat f$,
$\Psi_M(m,d)=[\hat f(t,m,d)-\hat f(t',m,d)]
-\{\E[\hat f(t,M,d)\mid T=t,D=d]-\E[\hat f(t',M,d)\mid T=t',D=d]\}$.
(a) If $\hat f$ is free of $m$ the two brackets coincide.
(b) d-separation implies $Y\indep M\mid T,D$, so the regression does not depend on $m$.
For the sufficient conditions, take a path between $M$ and $Y$ and look at its edge at
$Y$. If the edge comes from a parent of $Y$, that parent lies in $\{T\}\cup D$, so it is
conditioned on, and it is not a collider on the path. If the edge goes to a child of
$Y$, the path cannot be directed all the way from $Y$ to $M$, because $M$ is not a
descendant of $Y$; so it contains a collider that is a descendant of $Y$, and neither
that collider nor any of its descendants is an input. Either way the path is blocked.
(c) If $M\indep T\mid D$, the law of $M$ given $D=d$ is the same in both arms, so the
expectation of the first bracket over that law equals the second. If in addition
$\hat f=a(\tau,d)+b(m,d)$, both brackets equal $a(t,d)-a(t',d)$.
\end{proof}

On a chain $T\to M_1\to\dots\to M_k\to Y$ with $k\ge2$, with or without an edge
$T\to Y$, a well-specified model has $\Psi_{M_i}\equiv0$ for $i<k$ by (b), and
$\Psi_{M_k}$ has mean zero given the other mediators by (c). These zeros are not a loss
of the chain's effect. For the same model the contributions fixed last in the PE game
are the same: zero for $i<k$, because fixing $M_k$ already removes everything the chain
carries, and $-\Psi_{M_k}$ for the last node (Proposition~\ref{prop:pw-pe-app}a).
PW-SHAP's path-level effect of the chain, like the PE value of its nodes taken as one
block, returns the whole effect (Proposition~\ref{prop:pw-pe-app}c). What PE-SHAP adds on
such a chain is a division of that effect among the nodes. We do not claim (b) for
every upstream mediator in every graph: latent confounding, conditioning on a descendant
of $Y$, or misspecification of $\hat f$ leave residual dependence, and a fitted model
only approximates $f^\star$. We make no claim about how often these cases occur.

\subsection{Synthetic benchmarks: full results}
\label{sec:scm-benchmarks-figure}\label{app:results}

\paragraph{Structural equations.} The graphs are in Figure~\ref{fig:sem-dgps}; all noise terms are independent $\mathcal N(0,0.5^2)$.
\begin{align*}
\text{S1:}\quad & T\sim\mathrm{Bern}(0.5),\quad M_1=0.8\,T+U_1,\quad M_2=0.7\,M_1+U_2,\quad Y=0.5\,T+M_2+U_Y;\\
\text{S2:}\quad & T\sim\mathrm{Bern}(0.5),\quad M_1=0.5\,T+U_1,\quad M_2=0.7\,T+U_2,\\
& Y=0.3\,T+0.2\,M_1-1.1\,M_2+0.2\,M_1T+0.8\,M_1M_2+U_Y;\\
\text{S3:}\quad & W\sim\mathcal N(0.3,0.5^2),\quad T\sim\mathrm{Bern}(\mathrm{clip}_{[0,1]}(0.8-W)),\\
& M_1=0.5\,T+U_1,\quad M_2=0.7\,M_1+0.3\,T+U_2,\\
& Y=W+T-0.8\,M_1^2-0.5\,TM_1+0.4\,M_1M_2+U_Y.
\end{align*}

\begin{table}[h]\centering\footnotesize
\caption{Causal Shapley's direct and indirect effects of $T$~\citep{heskes2020causal} on the benchmarks, averaged over the first 100 untreated held-out rows per run; mean $\pm$ SD over the same 20 retrained models. In brackets: the value for an ideal model, equal to the true outcome function (untreated-population mean).}\label{tab:causal-shapley}
\begin{tabular}{lcc}\toprule
Benchmark & $\phi_T^{\mathrm{dir}}$ & $\phi_T^{\mathrm{ind}}$\\\midrule
S1 & $-0.247\pm0.012\,(-0.250)$ & $-0.092\pm0.007\,(-0.093)$\\
S2 & $-0.172\pm0.010\,(-0.175)$ & $+0.117\pm0.007\,(+0.121)$\\
S3 & $-0.312\pm0.018\,(-0.319)$ & $+0.020\pm0.006\,(+0.023)$\\
\bottomrule\end{tabular}\end{table}

\subsection{Additional Theoretical Results}

\subsubsection{Marginal Shapley in Linear Models}
\label{sec:marginal-sv-interpretation}

To illustrate the interpretation of Marginal Shapley values, consider a linear model with two features:

\begin{equation*}
    f(x_1, x_2) = \beta_1 x_1 + \beta_2 x_2.
\end{equation*}

We compute the marginal Shapley values for feature \( X_1 \) with two coalition orders:

\begin{align*}
    \phi_{1, \emptyset}^{f, \text{marginal}} &= \left( \beta_1 x_1 + \beta_2 \mathbb{E}[X_2] \right) - \left( \beta_1 \mathbb{E}[X_1] + \beta_2 \mathbb{E}[X_2] \right) \\
    &= \beta_1 (x_1 - \mathbb{E}[X_1]). \\
    \phi_{1, \{2\}}^{f, \text{marginal}} &= \left( \beta_1 x_1 + \beta_2 x_2 \right) - \left( \beta_1 \mathbb{E}[X_1] + \beta_2 x_2 \right) \\
    &= \beta_1 (x_1 - \mathbb{E}[X_1]).
\end{align*}

The full marginal Shapley attribution for feature \( X_1 \):

\begin{align*}
    \phi_1^{f, \text{marginal}} &= \frac{1}{2} \left( \phi_{1, \emptyset}^{f, \text{marginal}} + \phi_{1, \{2\}}^{f, \text{marginal}} \right) \\
    &= \beta_1 (x_1 - \mathbb{E}[X_1]).
\end{align*}

\subsubsection{Conditional Shapley in Linear Models}
\label{sec:conditional-sv-interpretation}
To illustrate the interpretation of Conditional Shapley values, consider a linear model with two features:

\begin{equation*}
    f(x_1, x_2) = \beta_1 x_1 + \beta_2 x_2.
\end{equation*}

The conditional Shapley values for feature \(X_1\) can be derived as follows:

\begin{align*}
\phi_{1, \emptyset}^{f, \text{cond}}
&= \left( \beta_1 x_1 + \beta_2 \cdot \mathbb{E}[X_2 \mid X_1 = x_1] \right)
   - \left( \beta_1 \cdot \mathbb{E}[X_1] + \beta_2 \cdot \mathbb{E}[X_2] \right) \\
&= \beta_1 (x_1 - \mathbb{E}[X_1]) + \beta_2 \left( \mathbb{E}[X_2 \mid X_1 = x_1] - \mathbb{E}[X_2] \right), \\[0.5em]
\phi_{1, \{2\}}^{f, \text{cond}}
&= \left( \beta_1 x_1 + \beta_2 x_2 \right)
   - \left( \beta_1 \cdot \mathbb{E}[X_1 \mid X_2 = x_2] + \beta_2 x_2 \right) \\
&= \beta_1 \left( x_1 - \mathbb{E}[X_1 \mid X_2 = x_2] \right).
\end{align*}

The final attribution for feature \(X_1\) is the average over these two permutations:

\begin{equation*}
\begin{aligned}
\phi_1^{f, \text{cond}}
&= \frac{1}{2} \left( \phi_{1, \emptyset}^{f, \text{cond}} + \phi_{1, \{2\}}^{f, \text{cond}} \right) \\
&= \frac{1}{2} \Big[ \beta_1 (x_1 - \mathbb{E}[X_1])
    + \beta_1 (x_1 - \mathbb{E}[X_1 \mid X_2 = x_2]) \\
&\quad\quad + \beta_2 (\mathbb{E}[X_2 \mid X_1 = x_1] - \mathbb{E}[X_2]) \Big].
\end{aligned}
\label{eq:conditional}
\end{equation*}

\subsubsection{Path-Wise vs Causal Shapley Across Mediation Structures}

This experiment compares Path-Wise Shapley (PW-SHAP) values with Causal Shapley values on their ability to attribute model output to specific causal pathways. The effect happens only through the mediators, with no direct effect of $T$ and no interactions. We generate synthetic datasets under four structural settings: neither $C_1$ nor $C_2$ is a mediator, only $C_1$, only $C_2$, and both. The mediating variables are defined as
\begin{align*}
C_1^{\text{med}} &= \tfrac35\,U + \tfrac25\,(1 - T),\quad U \sim U(0,1), \\
C_2^{\text{med}} &\sim \text{Bern.}\big((1 - T) \cdot 0.6 + 0.2\big),
\end{align*}
so that $T$ shifts the distribution of $C_j$ whenever $C_j$ is mediating. These mediation processes are those of \citet[Supplements~E.3 and~H.1]{ter2023pwshap}, with a different sample size, outcome and set of scenarios. When $C_j$ is not a mediator it is sampled independently of $T$: $C_1 \sim U(0,1)$, $C_2 \sim \text{Bern.}(0.5)$. The outcome is $Y = C_1 + C_2$ across all four settings, so $T$ affects $Y$ only through whichever $C_j$ is mediating. The four data-generating processes are summarised in Figure~\ref{fig:pw-comparison}.

For each setting we train a degree-2 polynomial regression $\hat{Y} = f(T, C_1, C_2)$ on a 50/50 split of the simulated data. The trained $\hat{Y}$ is the target of explanation. PE-SHAP is computed on the same fitted model by row pinning (the mediators are parallel and there are no pre-treatment inputs), at every test sample. We report the per-sample absolute attribution averaged across the test set, and the mean and standard deviation across $20$ Monte Carlo repetitions. Where $C_1$ mediates, all three methods are averaged over the test samples with $C_1$ in $[0.4,0.6]$, the only values that occur under both treatments.

\begin{figure}[ht]
\centering
\footnotesize
\begin{tabular}{cccc}
$\begin{array}{l}
\begin{cases}
T \sim \text{Bern.}(0.5) \\
C_1 \sim U(0,1) \\
C_2 \sim \text{Bern.}(0.5) \\
Y = C_1 + C_2
\end{cases} \\
\textbf{Mediators: } \emptyset
\end{array}$
&
$\begin{array}{l}
\begin{cases}
T \sim \text{Bern.}(0.5) \\
C_1^{\text{med}} \\
C_2 \sim \text{Bern.}(0.5) \\
Y = C_1 + C_2
\end{cases} \\
\textbf{Mediators: } \{C_1\}
\end{array}$
&
$\begin{array}{l}
\begin{cases}
T \sim \text{Bern.}(0.5) \\
C_1 \sim U(0,1) \\
C_2^{\text{med}} \\
Y = C_1 + C_2
\end{cases} \\
\textbf{Mediators: } \{C_2\}
\end{array}$
&
$\begin{array}{l}
\begin{cases}
T \sim \text{Bern.}(0.5) \\
C_1^{\text{med}} \\
C_2^{\text{med}} \\
Y = C_1 + C_2
\end{cases} \\
\textbf{Mediators: } \{C_1, C_2\}
\end{array}$
\\
\end{tabular}
\caption{DGPs for simple mediation structures.}
\label{fig:pw-comparison}
\end{figure}

\begin{table}[h]
\centering
\small
\setlength{\tabcolsep}{4pt}
\caption{Path-Wise Shapley vs. PE-SHAP vs. Causal Shapley effects on synthetic mediation scenarios. Each cell is the per-sample absolute attribution averaged over the test set (where $C_1$ mediates, over the test samples with $C_1$ in $[0.4,0.6]$), shown as mean $\pm$ SD over $20$ runs, each with fresh data and a refitted model. PE-SHAP is computed on the same fitted models. Its exact values are $0.4$ ($C_1$) and $0.6$ ($C_2$) for a mediating covariate and $0$ otherwise.}
\label{tab:tracing-paths}
\renewcommand{\arraystretch}{1.3}
\begin{tabular}{lccccc}
\toprule
\textbf{Structure} & $|\psi_{T \rightarrow C_1 \rightarrow Y}|$ & $|\psi_{T \rightarrow C_2 \rightarrow Y}|$ & $|\phi^{\mathrm{PE}}_{C_1}|$ & $|\phi^{\mathrm{PE}}_{C_2}|$ & $|\phi_{\text{indirect}}|$ \\
\midrule
$C_1$, $C_2$       & $0.022\pm0.002$ & $0.046\pm0.019$ & $0.029\pm0.027$ & $0.060\pm0.037$ & $0.042\pm0.001$ \\
$C_1$-M, $C_2$     & $0.403\pm0.019$ & $0.050\pm0.024$ & $0.398\pm0.016$ & $0.067\pm0.041$ & $0.102\pm0.013$ \\
$C_1$, $C_2$-M     & $0.029\pm0.022$ & $0.574\pm0.039$ & $0.024\pm0.017$ & $0.618\pm0.048$ & $0.143\pm0.010$ \\
$C_1$-M, $C_2$-M   & $0.403\pm0.030$ & $0.594\pm0.086$ & $0.405\pm0.023$ & $0.599\pm0.038$ & $0.252\pm0.014$ \\
\bottomrule
\end{tabular}
\end{table}

Table~\ref{tab:tracing-paths} matches the true structure. The mediator shifts are $0.4$ for $C_1$ and $0.6$ for $C_2$. PW-SHAP and PE-SHAP both recover these values for each active path and are near zero otherwise. Causal Shapley's indirect effect of $T$ combines the routes into one number, small with no mediation, larger with one mediator, and largest when both are active.

In short, PW-SHAP and PE-SHAP separate effects by pathway, while Causal Shapley's indirect effect of $T$ combines the routes into one number, which can hide individual contributions.

\subsection{Larger mediator sets}\label{app:scaling}
Design: $T\sim\mathrm{Bern}(0.5)$, $M_k=\alpha_kT+U_k$, $U_k\sim\mathcal N(0,0.5^2)$, $\hat Y=\beta_0T+\sum_k\beta_kM_k+\sum_{k<l}\gamma_{kl}M_kM_l$, zero reference; the closed form of the PE-SHAP values is in Appendix~\ref{app:kdesign}. Coalition values are estimated by row pinning: the mediators are parallel and there are no pre-treatment inputs, so each arm's rows can be used with the pinned mediators overwritten. The coefficients are stored with the code: for $K=10$ ten interaction pairs with $\lambda_{\mathrm{all}}=1.978$ and largest $|\phi_k|=0.76$; for $K=20$ twelve pairs with $\lambda_{\mathrm{all}}=-3.10$. Table~\ref{tab:scaling} reports, for $K=10$, mean $\pm$ SD over 20 data sets of $N=20{,}000$ rows (for the true function the $\pm$ is data variation only; for the MLP it adds a retrained model per data set), and, for $K=20$, the true function on one data set of $N=100{,}000$ rows with five permutation repeats per budget (mean $\pm$ SD over repeats). The $K=20$ rows therefore measure the sampling error of the permutation estimator and the finite-sample error of the coalition values, not model fit. Run times are wall-clock on an Apple M2 Pro (10 cores), excluding data generation and model training.

\begin{table}[h]\centering\footnotesize\setlength{\tabcolsep}{4pt}
\caption{Scaling. Top: $K=10$, exact enumeration of the $1{,}024$ coalitions; largest error over the ten mediators against the closed-form values. Bottom: $K=20$, permutation sampling with $P$ permutations; ``distinct'' is the number of coalitions evaluated.}\label{tab:scaling}
\begin{tabular}{@{}lcc@{}}\toprule
$K=10$ & true function & fitted MLP\\\midrule
largest error & $0.010\pm0.003$ & $0.071\pm0.020$\\
enumeration time (s) & $2.2\pm0.1$ & $5.6\pm0.4$\\\bottomrule
\end{tabular}

\medskip
\begin{tabular}{@{}lcccc@{}}\toprule
$K=20$, $P$ & largest error & distinct & share of $2^{20}$ & time (s)\\\midrule
10 & $0.175\pm0.046$ & $186$ & $0.02\%$ & $0.9$\\
30 & $0.137\pm0.052$ & $539$ & $0.05\%$ & $2.6$\\
100 & $0.062\pm0.024$ & $1{,}686$ & $0.16\%$ & $7.9$\\
300 & $0.025\pm0.007$ & $4{,}741$ & $0.45\%$ & $22.5$\\
1000 & $0.012\pm0.004$ & $14{,}450$ & $1.38\%$ & $68.3$\\\bottomrule
\end{tabular}\end{table}

\subsection{Real-data experimental setup}
\label{sec:real-data-setup}

\paragraph{German Credit.}
The German Credit dataset~\citep{hofmann1994uci} is a publicly available UCI benchmark of 1{,}000 anonymised credit applicants described by 9 features (6 categorical, 3 numerical), with a binary low/high credit-risk label. It is imbalanced by gender (31\% female, 69\% male) and has a higher high-risk rate among women (0.35) than men (0.28); the imbalance signals a possible selection effect~\citep{arah2019analyzing}. We train an MLP classifier with hidden layers $(100, 50)$ on each of $20$ stratified 50/50 splits, predicting credit risk from \{\texttt{Age}, \texttt{Sex}, \texttt{Saving accounts}, \texttt{Credit amount}\}. Encodings: female $=1$; high risk $=1$; savings little $0$, moderate $1$, quite rich $2$, rich $3$, missing $4$ ($183$ applicants). The counterfactual pair is two individuals (Age=34, Saving accounts=moderate, Credit amount=1{,}569) identical except in \texttt{Sex}. Coalition values are computed as for COMPAS, with age weights; the unweighted values are a sensitivity to the adjustment. PW-SHAP's effects use same-sex applicants within $0.4$ SD of the reference age, which assumes that savings and amount are unrelated given sex and age.

\paragraph{COMPAS.}
We use the two-year file of the ProPublica COMPAS release~\citep{angwin2022machine} (\path{compas-scores-two-years.csv}) with the standard recidivism-cohort filter: charge cases within $\pm 30$ days of arrest, \texttt{is\_recid}$\neq-1$, a COMPAS score present, valid \texttt{c\_charge\_degree}, and race in \{African-American, Caucasian\}: $5{,}278$ defendants ($3{,}175$ African-American, $2{,}103$ Caucasian), one row each. Mediators are \texttt{priors\_count}, \texttt{juv\_fel\_count}, and \texttt{c\_charge\_degree} (re-encoded to a binary felony/misdemeanor flag). We train an MLP classifier with hidden layers $(100, 50)$ on each of $20$ stratified 70/30 splits, no defendant on both sides, predicting two-year recidivism from \{race, age, priors, juv\_fel, charge\}. The reference defendant has the cohort medians (age $31$, two priors, no juvenile felony, felony charge), the same in every split; PE-SHAP fixes the mediators at these values, and PW-SHAP also uses the age. Coalition values are computed on the test split: each group's rows are used with the fixed mediators set to the reference values, and the rows are reweighted (using a logistic regression of race on age) so that both groups have the same age distribution; age itself is therefore not fixed but averaged over. PW-SHAP's $\Psi_j$ needs real defendants (donors) who resemble the reference: we use the test rows of each group within $0.4$ SD of the reference age (about $\pm5$ years) that also have the reference's values of the other mediators (\texttt{priors\_count} within $\pm1$). The range in Section~\ref{sec:compas} also uses windows of $0.2$ and $0.8$ SD (about $\pm2$ and $\pm9$ years), \texttt{priors\_count} matched exactly, and donors matched on age only, which ignores the other mediators.

\subsection{Local-decomposition side table (S2)}
\label{sec:local-decomposition-side-table}

Companion table to the bar chart in Figure~\ref{fig:local-decomposition}: raw PE-SHAP effects $\lambda$, PW-SHAP effects $\Psi$, and Causal Shapley direct/indirect attributions on the same two samples ($\mathbf{x}_1, \mathbf{x}_2$).

\begin{table}[h]
\centering
\footnotesize
\renewcommand{\arraystretch}{1.0}
\setlength{\tabcolsep}{3pt}
\caption{Per-sample raw values for the local decomposition of Figure~\ref{fig:local-decomposition} (S2). Mean $\pm$ SD over 20 runs; in brackets, the value for the ideal model, equal to the true outcome function.}
\label{tab:local-decomposition-side}
\begin{tabular}{@{}l r@{\,}l r@{\,}l@{}}
\toprule
& \multicolumn{2}{c}{$\mathbf{x}_1\; {\scriptstyle(M_1{=}0.50)}$} & \multicolumn{2}{c}{$\mathbf{x}_2\; {\scriptstyle(M_1{=}1.50)}$} \\
\midrule
\multicolumn{5}{@{}l}{\textit{PE-SHAP}} \\
$\lambda_{M_1}$       & $+0.101$ & ${\scriptstyle\pm 0.019\,(+0.100)}$ & $-0.591$ & ${\scriptstyle\pm 0.073\,(-0.660)}$ \\
$\lambda_{M_2}$       & $-0.769$ & ${\scriptstyle\pm 0.027\,(-0.770)}$ & $-0.769$ & ${\scriptstyle\pm 0.027\,(-0.770)}$ \\
$\lambda_{M_1,M_2}$   & $-0.376$ & ${\scriptstyle\pm 0.036\,(-0.390)}$ & $-0.515$ & ${\scriptstyle\pm 0.090\,(-0.590)}$ \\
\midrule
\multicolumn{5}{@{}l}{\textit{PW-SHAP (sign reversed, as in Table~\ref{tab:main-results})}} \\
$-\Psi_{M_1}$         & $+0.394$ & ${\scriptstyle\pm 0.018\,(+0.380)}$ & $+0.255$ & ${\scriptstyle\pm 0.088\,(+0.180)}$ \\
$-\Psi_{M_2}$         & $-0.477$ & ${\scriptstyle\pm 0.042\,(-0.490)}$ & $+0.077$ & ${\scriptstyle\pm 0.074\,(+0.070)}$ \\
\midrule
\multicolumn{5}{@{}l}{\textit{Causal Shapley (T)}} \\
$\phi^{\mathrm{dir}}_T$& $+0.175$ & ${\scriptstyle\pm 0.014\,(+0.175)}$ & $+0.210$ & ${\scriptstyle\pm 0.019\,(+0.225)}$ \\
$\phi^{\mathrm{ind}}_T$& $-0.046$ & ${\scriptstyle\pm 0.007\,(-0.049)}$ & $0.000$ & ${\scriptstyle\pm 0.007\,(-0.003)}$ \\
\bottomrule
\end{tabular}
\end{table}

\clearpage\subsection{Real-data result tables}
\label{sec:real-data-tables}

\begin{table}[ht]
\centering
\small
\setlength{\tabcolsep}{4pt}
\caption{German Credit: attributions at the reference applicant (age 34, savings ``moderate'', credit amount 1{,}569) over $20$ retrained models, with the number of models in which the value is positive. PE-SHAP by row pinning with age weights, and without them as a sensitivity to the adjustment; PW-SHAP shown as $-\Psi$ (sign reversed), with same-sex donors within $0.4$ SD of the reference age. Savings has the larger attribution in $14$, $15$ and $14$ of the $20$ models (PE-SHAP with and without weights, PW-SHAP). Faithfulness gap: comprehensiveness at $k=1$ with savings masked minus that with amount masked, for the reference applicant as a woman and as a man, with all same-sex held-out applicants as donors; with two mediators, the margin of either ranking over a random one is half this gap. Test accuracy of the model: $0.670\pm0.015$.}
\label{tab:german-null}
\begin{tabular}{@{}lcc@{}}
\toprule
 & mean $\pm$ SD & positive in \\
\midrule
PE-SHAP, savings & $-0.055\pm0.097$ & $6$ of 20 \\
PE-SHAP, amount & $-0.032\pm0.051$ & $6$ of 20 \\
\quad without age weights, savings & $-0.057\pm0.110$ & $6$ of 20 \\
\quad without age weights, amount & $-0.046\pm0.058$ & $4$ of 20 \\
PW-SHAP, savings & $-0.153\pm0.252$ & $5$ of 20 \\
PW-SHAP, amount & $-0.112\pm0.129$ & $3$ of 20 \\
faithfulness gap, woman & $0.073\pm0.157$ & $14$ of 20 \\
faithfulness gap, man & $0.016\pm0.099$ & $12$ of 20 \\
\bottomrule
\end{tabular}
\end{table}

\begin{table}[ht]
\centering
\small
\setlength{\tabcolsep}{4pt}
\caption{Path-wise attribution of \texttt{Race} on COMPAS through three mediators (\texttt{priors\_count}, \texttt{juv\_fel\_count}, \texttt{c\_charge\_degree}). PE-SHAP entries are Shapley-aggregated $\phi^{\mathrm{PE}}_{M_j}$ values; by efficiency they sum to $\lambda_{M_1, M_2, M_3}$, the portion of the effect eliminated by fixing all three mediators. PW-SHAP is shown as $-\Psi_j$ (sign reversed, as in Table~\ref{tab:main-results}). Numbers reported as mean $\pm$ SD over $R=20$ retrained models. Population-level reference, standardised over age: $\mathrm{ATE} = +0.094\pm0.016$.}
\label{tab:compas-results}
\begin{tabular}{@{}l c c c c@{}}
\toprule
\textbf{Method} & $M_1 = $ \texttt{priors} & $M_2 = $ \texttt{juv\_fel} & $M_3 = $ \texttt{charge} & \textbf{Total} \\
\midrule
PW-SHAP ($-\Psi$) & $+0.091{\scriptstyle\pm0.033}$ & $0.000{\scriptstyle\pm0.001}$ & $-0.012{\scriptstyle\pm0.024}$ & --- \\
PE-SHAP        & $+0.075{\scriptstyle\pm0.016}$ & $0.000{\scriptstyle\pm0.002}$ & $+0.005{\scriptstyle\pm0.007}$ & $+0.080{\scriptstyle\pm0.021}$ \\
\bottomrule
\end{tabular}
\end{table}

\begin{table}[ht]
\centering
\footnotesize
\setlength{\tabcolsep}{3pt}
\caption{COMPAS: PE-SHAP at the reference defendant under alternative assumptions, on the same $20$ retrained models (mean $\pm$ SD; ATE and $\lambda_{M_1,M_2,M_3}$ as means). G0 is the graph of Section~\ref{sec:compas}. G1 drops the age weights while age stays a model input, so its effect of race is the unadjusted contrast between the groups: a sensitivity to the adjustment, not another graph. G2 and G3 add one edge between mediators; when the parent of the edge is fixed and its child is free, each arm is restricted to the defendants whose parent equals the fixed value and reweighted by the probability of that value given race and age (the smallest such group is in the last column). This assumes that, among defendants of the same race and age, the parent is related to the other two mediators only through the added edge. So, unlike in G0, the parent shares no unobserved cause with them. $\lambda_{M_1,M_2,M_3}$ does not depend on the edges among the mediators, so it is the same in G0, G2 and G3; only its division changes. The table is not a test of the graph: the observed association of the mediators given age is compatible with either edge, both, or unobserved common causes.}
\label{tab:compas-sensitivity}
\resizebox{\textwidth}{!}{\begin{tabular}{@{}lcccccc@{}}
\toprule
Setting & $\phi^{\mathrm{PE}}_{\text{priors}}$ & $\phi^{\mathrm{PE}}_{\text{juv}}$ & $\phi^{\mathrm{PE}}_{\text{charge}}$ & ATE & $\lambda_{M_1,M_2,M_3}$ & smallest group \\
\midrule
G0: graph of Section~\ref{sec:compas} & $.075\pm.016$ & $.000\pm.002$ & $.005\pm.007$ & $.094$ & $.080$ & --- \\
G1: G0 without age weights & $.056\pm.015$ & $.000\pm.002$ & $.003\pm.008$ & $.131$ & $.059$ & --- \\
G2: G0 with \texttt{juv\_fel\_count} $\to$ \texttt{priors\_count} & $.072\pm.016$ & $.004\pm.002$ & $.005\pm.007$ & $.094$ & $.080$ & $586$ \\
G3: G0 with \texttt{priors\_count} $\to$ charge & $.071\pm.016$ & $.000\pm.002$ & $.009\pm.009$ & $.094$ & $.080$ & $65$ \\
\bottomrule
\end{tabular}}
\end{table}

\begin{table}[ht]
\centering
\small
\setlength{\tabcolsep}{4pt}
\caption{COMPAS faithfulness at $k=1$ for the reference defendant with race set to African-American (AA) or Caucasian (C), mean $\pm$ SD over the $20$ retrained models. The score is the probability of the class predicted for the defendant: ``no recidivism'' in $20$ of the $20$ models for AA and in $18$ for C (predicted probabilities of recidivism $0.421\pm0.022$ and $0.466\pm0.028$). Masked mediators are replaced by the values of each held-out defendant of the same group, and the scores are averaged over all of them. These defendants have on average $4.2$ priors in the AA group and $2.3$ in the C group. Comprehensiveness (comp.): the drop in the score when the mediator ranked first is masked (larger is better); sufficiency (suff.): the drop when the other two are masked (smaller is better); random: the mean over all six rankings. Gain of \texttt{priors\_count} first: comprehensiveness minus random, and random minus sufficiency, so that positive is better than random; the last row counts the retrained models in which \texttt{priors\_count} first beats random. The methods' rankings quoted in Section~\ref{sec:compas} are by absolute attribution. PW-SHAP's uses matched donors within $0.4$ SD of the reference age. Causal Shapley's explains the defendant's prediction with all five inputs as players under the assumed graph, with the same age window.}
\label{tab:compas-faith}
\begin{tabular}{@{}l cc cc@{}}
\toprule
 & \multicolumn{2}{c}{AA member} & \multicolumn{2}{c}{C member} \\
\cmidrule(lr){2-3}\cmidrule(lr){4-5}
Ranking & comp. & suff. & comp. & suff. \\
\midrule
\texttt{priors\_count} first & $0.055\pm0.017$ & $-0.025\pm0.011$ & $-0.002\pm0.018$ & $-0.016\pm0.023$ \\
\texttt{juv\_fel\_count} first & $0.004\pm0.003$ & $0.045\pm0.020$ & $0.000\pm0.002$ & $-0.025\pm0.037$ \\
charge degree first & $-0.029\pm0.012$ & $0.055\pm0.016$ & $-0.016\pm0.023$ & $-0.003\pm0.017$ \\
random & $0.010\pm0.008$ & $0.025\pm0.015$ & $-0.006\pm0.013$ & $-0.014\pm0.025$ \\
\midrule
gain over random & $0.045\pm0.010$ & $0.050\pm0.009$ & $0.004\pm0.008$ & $0.001\pm0.007$ \\
\quad models beating random & $20$ of 20 & $20$ of 20 & $14$ of 20 & $12$ of 20 \\
\bottomrule
\end{tabular}
\end{table}

\clearpage\subsection{Comparison of methods: chain behaviour and assumptions}\label{app:methods-full}
\begin{table}[h]\centering\footnotesize\setlength{\tabcolsep}{4pt}
\caption{What each causal Shapley method computes ($x_S$: features fixed at the explained
sample's values). The methods answer different questions; per-path resolution, chain
behaviour and assumptions are compared in Table~\ref{tab:methods-full}.}\label{tab:methods}
\begin{tabular}{@{}p{2.2cm}p{3.5cm}p{3.7cm}p{3.2cm}@{}}\toprule
Method & Coalition value or attributed quantity & Question answered & Attributions sum to\\\midrule
Causal Shapley \citep{heskes2020causal} & $\E[f(x_S,X_{\bar S})\mid\doop(X_S=x_S)]$ &
Direct and total indirect effect & $f(x)-\E[f(X)]$, over features\\\addlinespace[2pt]
Asymmetric Shapley \citep{frye2020asymmetric} & Conditional $v$ with orderings restricted
by the causal ordering & Credit that favours ancestors under the distal ordering & $f(x)-\E[f(X)]$, over features\\\addlinespace[2pt]
do-Shapley \citep{jung2022measuring} & $\E[\hat Y\mid\doop(X_S=x_S)]$ & Causal
contribution per feature & $f(x)-\E[f(X)]$, over features\\\addlinespace[2pt]
PW-SHAP \citep{ter2023pwshap} & Differences of coalition-conditional CATEs & Change in the
conditional treatment contrast when a mediator joins the conditioning set & No (their
\S3.3)\\\addlinespace[2pt]
Shapley Flow \citep{wang2021shapley} & Internal flow game on edges & Edge-level credit &
$f(x)-f(x')$, over the edges of any cut\\\addlinespace[2pt]
PE-SHAP (ours) & $\lambda_S=\ATE-\CDE(C_S=c_S)$ & Portion of the treatment effect erased
by freezing this mediator set & $\lambda_{\mathrm{all}}=\ATE-\CDE(c_{\mathrm{all}})$, over
mediators (raw $\lambda$'s do not)\\\bottomrule
\end{tabular}\end{table}

Table~\ref{tab:methods-full} completes Table~\ref{tab:methods} with each method's
per-path resolution, its behaviour on the mediators of a chain, and its key assumptions,
including the causal knowledge it needs.

\begin{table}[h]\centering\footnotesize\setlength{\tabcolsep}{4pt}
\caption{Continuation of Table~\ref{tab:methods}: per-path resolution, what each method
reports for the mediators inside a chain $T\to M_1\to M_2\to\hat Y$, and the assumptions
it needs.}\label{tab:methods-full}
\begin{tabular}{@{}p{2.1cm}p{2.0cm}p{4.2cm}p{4.4cm}@{}}\toprule
Method & Per-path? & Mediators inside a chain & Key assumptions\\\midrule
Causal Shapley & No (two-way split) & Per-feature values, mediators included. The treatment's indirect part is one aggregate, not a split of its effect among mediators & Causal graph or
partial causal ordering; confounding allowed within components\\\addlinespace[2pt]
Asymmetric Shapley & No & Favours ancestors under the distal ordering. Descendants keep their incremental credit & A partial causal ordering\\\addlinespace[2pt]
do-Shapley & No & As for Causal Shapley & A graph, possibly with latent confounders; every coalition
query identified\\\addlinespace[2pt]
PW-SHAP & Yes & May vanish for upstream mediators under downstream screening
(Appendix~\ref{app:pw}); the path-level variant returns the effect of the whole chain &
DAG, positivity\\\addlinespace[2pt]
Shapley Flow & Edges & Propagates credit through chains & A causal graph with its
structural equations; a baseline input $x'$\\\addlinespace[2pt]
PE-SHAP & Blocks (paths when blocks are path-disjoint) & Not zeroed by conditioning on
downstream mediators (can still be zero by cancellation) & DAG, Markov, positivity; for
the NIE link, pre-treatment inputs independent of the mediators; for the PSE link, an
additive block on a single path\\\bottomrule
\end{tabular}\end{table}

\paragraph{Shapley Flow.}
PE-SHAP and Shapley Flow~\citep{wang2021shapley} are complementary in target. Shapley Flow's edge credits are values of an internal flow game and are not claimed to align with named mediation estimands. PE-SHAP's per-mediator-block Shapley values target $\mathrm{ATE} - \mathrm{CDE}$, a classical mediation quantity, and their total aggregates to the NIE at the population level when the pre-treatment inputs are independent of the mediators under the reference intervention, while the value of an additive block that carries a single path matches its PSE. Shapley Flow is therefore the natural choice for fine-grained edge-level credit in general feature explanation. PE-SHAP is the natural choice when the question is \emph{how much of the treatment effect is removed by fixing a given mediator block}.

Because Shapley Flow attributes at the edge level via an internal flow game rather than at the mediator-block level via a named mediation estimand, its outputs are not on the same scale as PW-SHAP's or PE-SHAP's per-mediator values, and a side-by-side numerical contrast would not be meaningful. The worked examples of Appendix~\ref{app:examples} therefore contrast PE-SHAP with PW-SHAP, which shares its per-mediator attribution unit.

\paragraph{Restricted access to $\hat{f}$.}
When $\hat{f}$ is expensive to query at scale (e.g., a paid API or a large foundation
model) or otherwise restricted, a doubly robust (DR) estimator~\citep{bang2005doubly,
jung2022measuring} can substitute a learned outcome regression and propensity model for
direct queries to $\hat{f}$, following the do-Shapley framing of \citet{jung2022measuring}.
Such an estimator must correct for the intervention on the pinned mediators as well as
on the treatment; we do not develop it here and query $\hat f$ directly in all
experiments.

\clearpage
\section*{NeurIPS Paper Checklist}

\begin{enumerate}

\item {\bf Claims}
    \item[] Question: Do the main claims made in the abstract and introduction accurately reflect the paper's contributions and scope?
    \item[] Answer: \answerYes{}
    \item[] Justification: The abstract and introduction state the interventional game of PE-SHAP, the efficiency identity at every reference sample, the links to the natural indirect effect and the path-specific effect under stated conditions, and the relation of PW-SHAP's effects to positions of the same game; these match the results in Section~\ref{sec:proposed-solution} (Theorems~\ref{thm:lambda-pse} and~\ref{thm:population-effect-nie}, Proposition~\ref{prop:pw-pe}) and the experiments in Section~\ref{sec:experiments-results}, including the inconclusive German Credit case.

\item {\bf Limitations}
    \item[] Question: Does the paper discuss the limitations of the work performed by the authors?
    \item[] Answer: \answerYes{}
    \item[] Justification: The introduction (Section~\ref{sec:introduction}) states the assumption of a known causal DAG; Section~\ref{sec:limitations} (Limitations and future work) explicitly states the binary-treatment restriction and the combinatorial cost in the number of mediator blocks, and notes the lack of ground-truth validation outside the synthetic benchmarks.

\item {\bf Theory assumptions and proofs}
    \item[] Question: For each theoretical result, does the paper provide the full set of assumptions and a complete (and correct) proof?
    \item[] Answer: \answerYes{}
    \item[] Justification: All theorems and properties (Property~\ref{prop:cde-of-coalition-pishap}, Theorems~\ref{thm:lambda-pse} and~\ref{thm:population-effect-nie}, Proposition~\ref{prop:pw-pe}, axioms in App.~\ref{app:peshap-shapley}) state their assumptions explicitly and have full proofs in the Appendix.

    \item {\bf Experimental result reproducibility}
    \item[] Question: Does the paper fully disclose all the information needed to reproduce the main experimental results of the paper to the extent that it affects the main claims and/or conclusions of the paper (regardless of whether the code and data are provided or not)?
    \item[] Answer: \answerYes{}
    \item[] Justification: The synthetic SCMs (S1-S3) are fully specified in App.~\ref{sec:scm-benchmarks-figure}; the German Credit and ProPublica COMPAS datasets are publicly available; sample sizes, train/test splits, MLP architectures and MC repetitions are specified in Section~\ref{sec:experiments-results}, and the estimators of the coalition values in Section~\ref{sec:identification} and App.~\ref{sec:real-data-setup}.

\item {\bf Open access to data and code}
    \item[] Question: Does the paper provide open access to the data and code, with sufficient instructions to faithfully reproduce the main experimental results, as described in supplemental material?
    \item[] Answer: \answerYes{}
    \item[] Justification: Code reproducing all experiments is available at \url{https://github.com/causalhypothesis/pe-shap} (MIT licence); the synthetic SCMs are fully specified in App.~\ref{sec:scm-benchmarks-figure}, the German Credit dataset is publicly available from UCI~\citep{hofmann1994uci}, and the ProPublica COMPAS release is publicly available~\citep{angwin2022machine}.

\item {\bf Experimental setting/details}
    \item[] Question: Does the paper specify all the training and test details (e.g., data splits, hyperparameters, how they were chosen, type of optimizer) necessary to understand the results?
    \item[] Answer: \answerYes{}
    \item[] Justification: Section~\ref{sec:experiments-results} reports the sample size $N=10{,}000$, train/test splits (95/5 for population-level synthetic, 98/2 for local synthetic, 50/50 for German Credit, 70/30 for COMPAS), MLP hidden layer sizes ($(64,64)$ for synthetic and $(100,50)$ for German Credit and COMPAS), and the number of MC repetitions ($R=20$).

\item {\bf Experiment statistical significance}
    \item[] Question: Does the paper report error bars suitably and correctly defined or other appropriate information about the statistical significance of the experiments?
    \item[] Answer: \answerYes{}
    \item[] Justification: Synthetic-benchmark cells in Table~\ref{tab:main-results} and the local-decomposition table report mean $\pm$ 1 standard deviation across $R=20$ Monte Carlo runs (fresh data and retrained model per run), and the real-data tables mean $\pm$ 1 standard deviation over $20$ retrained models; the bar chart in Figure~\ref{fig:local-decomposition} shows error bars of one standard deviation.

\item {\bf Experiments compute resources}
    \item[] Question: For each experiment, does the paper provide sufficient information on the computer resources (type of compute workers, memory, time of execution) needed to reproduce the experiments?
    \item[] Answer: \answerYes{}
    \item[] Justification: All experiments are lightweight: small MLPs ($\le (100,50)$ hidden units), $N \le 100{,}000$ samples, and up to $K = 20$ mediators (the scaling study, App.~\ref{app:scaling}). Each MC run completes in minutes on a single laptop CPU; no GPU or cluster is required. Total compute for the reported experiments is on the order of a few CPU-hours.
    
\item {\bf Code of ethics}
    \item[] Question: Does the research conducted in the paper conform, in every respect, with the NeurIPS Code of Ethics \url{https://neurips.cc/public/EthicsGuidelines}?
    \item[] Answer: \answerYes{}
    \item[] Justification: The research uses only synthetic data and publicly available benchmarks (German Credit~\citep{hofmann1994uci} from UCI; ProPublica COMPAS~\citep{angwin2022machine}) and conforms with the NeurIPS Code of Ethics.

\item {\bf Broader impacts}
    \item[] Question: Does the paper discuss both potential positive societal impacts and negative societal impacts of the work performed?
    \item[] Answer: \answerYes{}
    \item[] Justification: PE-SHAP is an explainability tool aimed at improving transparency of model predictions in high-stakes settings; the German Credit case study probes gender-related bias and the COMPAS case study probes race-related bias in recidivism prediction. As with any attribution method, results can be misinterpreted if the assumed causal DAG is wrong, which the paper flags in the limitations.
    
\item {\bf Safeguards}
    \item[] Question: Does the paper describe safeguards that have been put in place for responsible release of data or models that have a high risk for misuse (e.g., pre-trained language models, image generators, or scraped datasets)?
    \item[] Answer: \answerNA{}
    \item[] Justification: The paper releases no high-risk data or pretrained models; the only artifact is an attribution method evaluated on synthetic SCMs and an existing public benchmark.

\item {\bf Licenses for existing assets}
    \item[] Question: Are the creators or original owners of assets (e.g., code, data, models), used in the paper, properly credited and are the license and terms of use explicitly mentioned and properly respected?
    \item[] Answer: \answerYes{}
    \item[] Justification: Both real datasets are cited. German Credit is the UCI Statlog German Credit data~\citep{hofmann1994uci} (CC BY 4.0, DOI 10.24432/C5NC77), used through the common ten-column redistribution. The ProPublica COMPAS release~\citep{angwin2022machine} was obtained from ProPublica's public repository, which states no licence. Neither file is redistributed. PW-SHAP~\citep{ter2023pwshap} and Causal Shapley~\citep{heskes2020causal} baselines are credited to their original papers.

\item {\bf New assets}
    \item[] Question: Are new assets introduced in the paper well documented and is the documentation provided alongside the assets?
    \item[] Answer: \answerYes{}
    \item[] Justification: The PE-SHAP implementation is documented in the repository README, including installation, data access, tests, experiment commands and licensing.

\item {\bf Crowdsourcing and research with human subjects}
    \item[] Question: For crowdsourcing experiments and research with human subjects, does the paper include the full text of instructions given to participants and screenshots, if applicable, as well as details about compensation (if any)?
    \item[] Answer: \answerNA{}
    \item[] Justification: The paper does not involve crowdsourcing or research with human subjects.

\item {\bf Institutional review board (IRB) approvals or equivalent for research with human subjects}
    \item[] Question: Does the paper describe potential risks incurred by study participants, whether such risks were disclosed to the subjects, and whether Institutional Review Board (IRB) approvals (or an equivalent approval/review based on the requirements of your country or institution) were obtained?
    \item[] Answer: \answerNA{}
    \item[] Justification: The paper does not involve human subjects, so no IRB approval is required.

\item {\bf Declaration of LLM usage}
    \item[] Question: Does the paper describe the usage of LLMs if it is an important, original, or non-standard component of the core methods in this research? Note that if the LLM is used only for writing, editing, or formatting purposes and does \emph{not} impact the core methodology, scientific rigor, or originality of the research, declaration is not required.
    \item[] Answer: \answerNA{}
    \item[] Justification: LLMs are not a component of the method. We used them as assistants to audit the proofs and code, draft experiments, and check parts of the code and tests. The authors reviewed all derivations, code and results and are responsible for them.

\end{enumerate}

\end{document}